\documentclass[preprint,12pt]{elsarticle}
\usepackage{caption}
\usepackage{graphicx}
\usepackage{transparent} 
\usepackage{subcaption}
\usepackage{algorithm}    
\usepackage{algpseudocode}
\usepackage{geometry}
\usepackage{amssymb}
\usepackage{amsmath}
\usepackage[bookmarks,bookmarksnumbered]{hyperref}
\hypersetup{colorlinks = true,
	linkcolor = blue,
	anchorcolor =red,
	citecolor = blue,
	filecolor = red,
	urlcolor = red,
	pdfauthor=author}

\begin{document}

\begin{frontmatter}



\title{Monthly Rainfall Forecasting Using Dynamic Bootstrap-Weighted Ensemble of Extreme Learning Machines with Mean Generating Function and Principal Component Analysis}


\author[label1]{Jiansheng Wu\corref{cor1}}
 \ead{wujiansheng@gxstnu.edu.cn}
 \cortext[cor1]{Corresponding Author: Jiansheng Wu}
 
 \author[label1]{Xing Zhang} 
\ead{zhangxing@gxstnu.edu.cn}

\author[label2]{Xiaoli Luo}
\ead{xlpeace2003@126.com}  
\affiliation[label1]{organization={School of Artificial Intelligence, Guangxi Science \& Technology Normal University},
            addressline={No.966 Tiebei Avenue}, 
            city={Laibin},
            postcode={546199}, 
            state={Guangxi},
             country={P.R.China}}

\affiliation[label2]{organization={Guangxi Meteorological Observatory},
	addressline={No.81 Minzu Avenue}, 
	city={Nanning},
	postcode={530022}, 
	state={Guangxi},
	country={P.R.China}}             
                
%% Abstract
\begin{abstract}
Monthly rainfall series are strongly nonlinear and nonstationary. We propose a Dynamic Bootstrap-Weighted Ensemble Extreme Learning Machine (DBW-ELM) for monthly rainfall forecasting. The model integrates mean generating function reconstruction, principal component analysis dimensionality reduction, dynamic bootstrap resampling and adaptive boosting: each boosting round trains a base regressor on a bootstrap subset drawn from an evolving sample-weight distribution, so persistently difficult samples receive sustained attention without dominating any individual learner. Base regressors are selected round-robin from a heterogeneous pool of five ELM variants to enrich feature representation. Validated on 888 months of rainfall data from Guangxi, China, DBW-ELM outperforms ELM-AdaBoost, Voting-ELM, XGBoost and LSTM, reducing the testing RMSE by 44.1\% with an NSE of 0.9466 at Liuzhou station and achieving consistent improvements at Guilin and Nanning stations. It also markedly outperforms the climatology and seasonal persistence reference forecasts. DBW-ELM is an accurate, robust and efficient method for operational monthly rainfall forecasting.
\end{abstract}

	%\centering
    %\includegraphics[width=0.85\textwidth]{ftg003.pdf} 
    %\caption{Framework of the proposed dynamic bootstrap-weighted ensemble extreme learning machine}

\begin{highlights}
\item A dynamic bootstrap-weighted ELM ensemble for monthly rainfall forecasting.
\item Round-robin selection of five heterogeneous ELM variants enriches feature diversity.
\item DBW-ELM cuts test RMSE by 44.1\% with the smallest generalisation loss.
\item Extreme rainfall peaks are forecast with the smallest errors among five models.
\end{highlights}

%% Keywords

\end{frontmatter}
%% \linenumbers  % disabled for arXiv submission
\section{Introduction}
\label{sec:intro}

Reliable monthly rainfall forecasts are essential for operational hydrology, supporting flash-flood early warning, reservoir scheduling, and agricultural planning. In southern China, where monsoon-driven precipitation exhibits pronounced seasonal concentration, timely flood alerts can substantially reduce casualties and economic losses~\cite{ref01,ref02}. Because rainfall evolution depends nonlinearly on atmospheric pressure, sea-surface temperature, and local orographic effects, capturing its temporal variability at the monthly scale remains a persistent challenge~\cite{ref03,ref04}.

Conventional approaches to monthly rainfall simulation rely mainly on parametric statistical models. Multiple linear regression, autoregressive moving-average (ARMA) models, and their extensions estimate a small set of coefficients by minimising squared errors against historical records~\cite{ref05,ref06,ref07}. While these structures are tractable and interpretable, they tend to revert to the mean and struggle to reproduce extreme wet or dry episodes~\cite{ref08,ref09}. The limitation stems from the inherent nonlinearity of atmospheric dynamics: monthly rainfall integrates multi-scale meteorological interactions that are difficult to encode through fixed functional forms~\cite{ref10,ref11}. Even conceptual hydrological models, which explicitly represent physical processes such as infiltration and runoff, often fail to yield precise monthly sequences when calibrated at the regional scale~\cite{ref12,ref13}.

Over the past two decades, machine learning (ML) has emerged as an alternative paradigm. Artificial neural networks, support-vector regression, and deep-learning architectures can approximate complex input--output mappings without requiring strict distributional assumptions such as independent and identically distributed residuals or Gaussian errors~\cite{ref14,ref15,ref16,ref17}. Empirical studies repeatedly report lower root-mean-square errors for ML-based forecasts than for linear statistical benchmarks on rainfall-related tasks~\cite{ref18,ref19}. By learning implicit representations from meteorological predictors, these models capture nonlinear dependencies that parametric models miss~\cite{ref20,ref21}.

Yet single-model ML solutions are sensitive to climate regime and initial conditions; no individual architecture dominates across all catchments and seasons. Ensemble and hybrid strategies mitigate this instability by combining multiple learners. For monthly streamflow forecasting, Chau and Wu~\cite{ref21} showed that data-driven ensembles improve prediction accuracy relative to single models. Talei et al.~\cite{ref22} coupled neuro-fuzzy inference with physical constraints for rainfall--runoff simulation, reporting enhanced robustness during extreme events. Maliyeckel et al.~\cite{ref23} stacked LightGBM and support-vector regression, obtaining lower RMSE than either learner alone. Wu~\cite{ref24} further demonstrated that a semi-parametric ensemble of linear regression and neural networks reduces variance compared with single-model counterparts. These studies confirm that model combination is beneficial, but they leave several issues unresolved.

First, bagging-style ensembles treat every bootstrap sample equally and therefore lack a mechanism to focus on observations that previous base learners misfit~\cite{ref13,ref25,ref26}. Second, mainstream boosting frameworks such as AdaBoost were designed for classification; their weight-update rules do not translate directly to continuous rainfall-value regression because regression residuals are unbounded and asymmetrically distributed~\cite{ref27,ref28}. Third, raw meteorological predictor sets often exhibit strong multicollinearity and high dimensionality, so that pre-processing and dimensionality reduction are needed before model training, yet the choice of pre-processing pipeline interacts with ensemble design in nontrivial ways.

This study proposes a Dynamic Bootstrap-Weighted Ensemble Extreme Learning Machine (DBW-ELM) to address the three issues above. The framework combines a two-stage pre-processing pipeline---mean generating function (MGF) followed by principal component analysis (PCA)---with a heterogeneous pool of extreme learning machine (ELM) base learners. Instead of drawing bootstrap samples with uniform probability, DBW-ELM maintains a weight distribution over the training set that is updated according to the regression residuals of the current ensemble. Subsequent base learners therefore concentrate on patterns that the existing ensemble has not yet captured. A residual-based weight-update rule, derived specifically for the regression setting, replaces the exponential loss used in classification AdaBoost. The weak-learner pool includes multiple kernel-ELM variants to ensure diverse nonlinear representations. We evaluate the framework on monthly rainfall records from Liuzhou, Guangxi, China, and compare it against four benchmarks---ELM-AdaBoost, Voting-ELM, XGBoost, and LSTM---examining both in-sample fit and out-of-sample generalisation through multiple quantitative criteria.

The rest of this paper is organised as follows. Section~\ref{sec:method} presents the DBW-ELM methodology, including the MGF--PCA pre-processing workflow, the kernel-ELM base-learner formulation, and the dynamic bootstrap-weighted boosting strategy. Section~\ref{sec:setup} describes the study region, data sources, experimental protocol, and hyperparameter settings. Section~\ref{sec:metrics} defines the evaluation metrics. Section~\ref{sec:res} reports the fitting and forecasting results and provides a comparative analysis. Section~\ref{sec:con} summarises the key findings and outlines directions for subsequent research.

\section{The DBW-ELM Framework for Monthly Rainfall Forecasting}
\label{sec:method}

This study develops a DBW-ELM model for monthly rainfall forecasting based on dynamic bootstrap resampling and weighted extreme-learning-machine ensembles. The proposed framework comprises six core modules. Theoretical derivations and algorithmic implementation for each module are detailed in Sections~\ref{subsec:mgf}--\ref{subsec:dbw}.

\subsection{Data Preprocessing via MGF and PCA}
\label{subsec:mgf}

The mean generating function (MGF), originally devised for climate time-series investigation, is a practical technique for extracting implicit periodic features from hydrological observation records~\cite{ref28,ref29,ref30}. It detects latent periodicity by computing mean values across varied time intervals. Recent hydrological research has combined MGF with advanced regression engines to improve runoff-prediction performance~\cite{ref31,ref32}.

Suppose the monthly rainfall time series is denoted by
\begin{equation}
	x = \{x_1, x_2, \ldots, x_n\},
	\label{eq:series}
\end{equation}
where $n$ denotes the sample size and $x_t$ is the rainfall observation in month $t$. For a given candidate period $T$ ($1 \leq T \leq m$, with $m = \lfloor n/2 \rfloor$), the MGF is defined as:
\begin{equation}
	\bar{x}_T(i) = \frac{1}{n_T}\sum_{j=0}^{n_T-1} x_{i+jT}, \quad i = 1, 2, \ldots, T,
	\label{eq:mgf}
\end{equation}
where $n_T = \lfloor n/T \rfloor$ counts the number of complete cycles for lag-$T$ sampling and $\lfloor\cdot\rfloor$ denotes the floor function. For $T = 1$, the expression reduces to the overall mean $\bar{x}_1(1) = \frac{1}{n}\sum_{t=1}^{n} x_t$.

An extended feature matrix $F \in \mathbb{R}^{n \times m}$ is constructed by mapping the MGF outputs back to the original time indices. Its $(t, T)$-th entry is:
\begin{equation}
	F_{tT} = \bar{x}_T(i_{tT}), \qquad i_{tT} = ((t-1) \bmod T) + 1,
	\label{eq:extend}
\end{equation}
where $i_{tT}$ indicates the phase of month $t$ within the period-$T$ cycle. Each column of $F$ stores the periodic mean profile for a fixed cycle length, and each row contains all MGF-derived features for a specific month.

Principal component analysis (PCA) is applied to $F$ to reduce feature multicollinearity and dimensionality. After centring each column of $F$ to zero mean, the covariance matrix is $C = \frac{1}{n}F^{\mathrm{T}}F$. Eigenvalue decomposition $C e_j = \lambda_j e_j$ ($j = 1, \ldots, m$) yields eigenvalues $\lambda_1 \geq \lambda_2 \geq \cdots \geq \lambda_m \geq 0$ and corresponding eigenvectors $e_j$. The first $R$ principal components are retained to meet a predefined cumulative variance threshold. The compressed feature matrix is:
\begin{equation}
	X = F E_R,
	\label{eq:pca}
\end{equation}
where $E_R = [e_1, e_2, \ldots, e_R]$. The feature-target pair $(X, y)$ with $y = x$ is passed to the ensemble regression stage.

In summary, the two-stage MGF--PCA workflow transforms raw monthly rainfall sequences into compact, informative feature matrices. MGF extracts multi-scale periodic patterns embedded in the hydrological time series, while PCA removes redundant correlations among periodic features while preserving dominant variance. The processed pairs establish a standardised input space for the DBW-ELM optimisation.

\subsection{Kernel Extreme Learning Machine}
\label{subsec:kelm}

Supervised learning builds predictive models from labelled samples and remains a long-standing topic in machine learning. Conventional back-propagation neural networks update interlayer weights iteratively via gradient descent. This scheme has two major drawbacks: high computational cost and strong sensitivity to manually selected hyperparameters such as initial weights and learning rates. Gradient-based optimisation often converges to local minima, slowing convergence or yielding sub-optimal solutions.

\begin{figure}[htbp]
	\centering
	\includegraphics[width=0.6\textwidth]{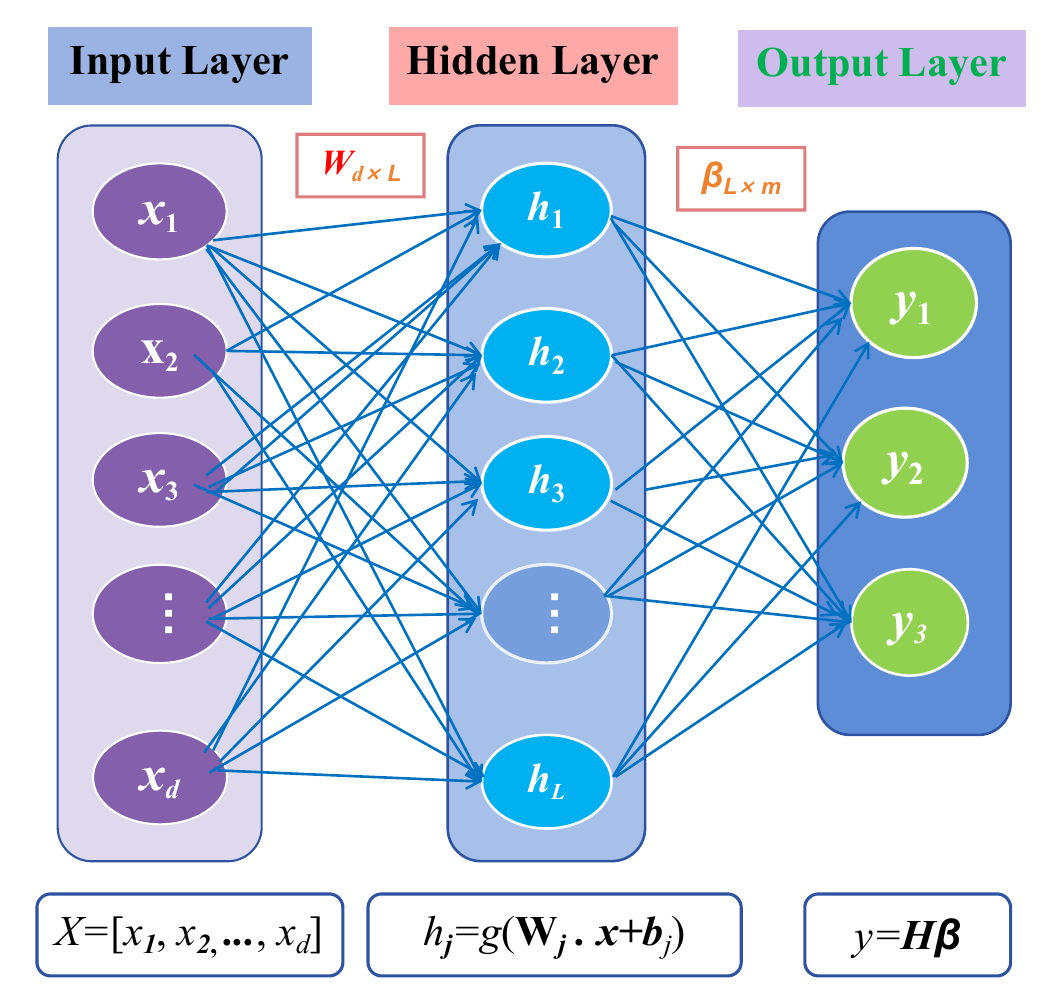}
	\caption{Extreme Learning Machine network architecture.}
	\label{fig:elm}
\end{figure}

Huang et al. proposed the extreme learning machine (ELM) in 2004 as a single-hidden-layer feedforward network with a non-iterative training strategy~\cite{ref33,ref34}. The input-to-hidden weights and hidden biases are randomly initialised and then fixed. Only the output weights are solved analytically via the Moore--Penrose pseudoinverse of the hidden-layer output matrix. Without iterative tuning, ELM trains rapidly and achieves satisfactory generalisation on most regression tasks. Its simplicity and efficiency have attracted considerable attention, particularly for applications requiring fast model construction. Fig.~\ref{fig:elm} sketches the ELM topology.

\begin{figure}[htbp]
	\centering
	\includegraphics[width=0.6\textwidth]{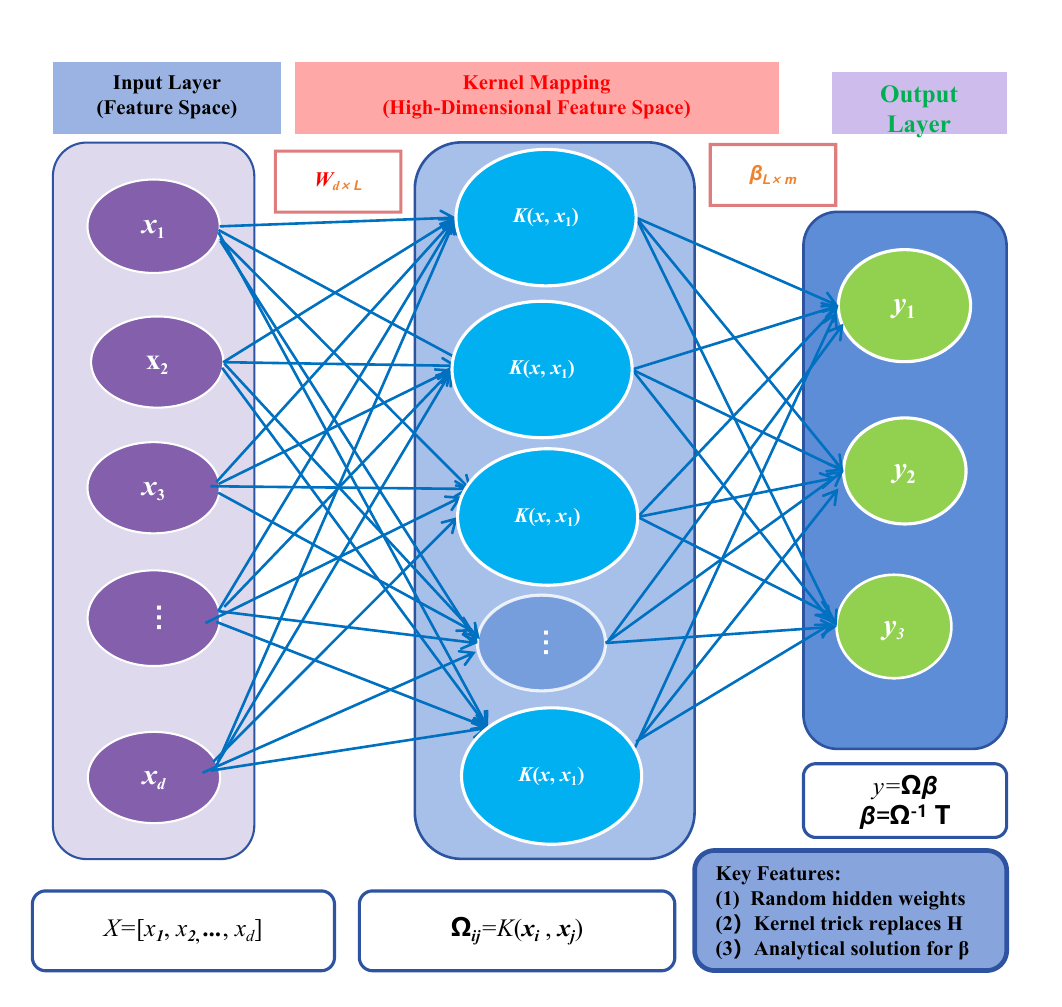}
	\caption{Kernel Extreme Learning Machine (KELM) architecture.}
	\label{fig:kelm}
\end{figure}

The kernel extreme learning machine (KELM) replaces the explicit hidden-layer feature mapping with a kernel transformation, which enhances nonlinear fitting capacity~\cite{ref35}. Kernel functions project input data into a high-dimensional feature space, making non-separable data linearly separable. Compared with classical machine-learning algorithms, KELM offers faster training, fewer adjustable hyperparameters, and a lower risk of overfitting~\cite{ref36}. However, large-scale datasets place heavy demands on memory and computation~\cite{ref37}. Fig.~\ref{fig:kelm} illustrates the KELM architecture.

Let the training dataset be denoted by $G = \{(\mathbf{X}_j, Y_j)\}_{j=1}^{N}$, where $\mathbf{X}_j \in \mathbb{R}^{n}$ is the input feature vector and $Y_j \in \mathbb{R}$ is the corresponding target. The ELM output for sample $j$ is:
\begin{equation}
	Z_j = \sum_{i=1}^{L} \beta_i g(\mathbf{W}_i \mathbf{X}_j + b_i), \quad j = 1, 2, \cdots, N,
	\label{eq:elmout}
\end{equation}
where $\mathbf{W}_i$ are the input-hidden weights, $\beta_i$ are the hidden-output weights, $b_i$ is the bias of the $i$-th hidden node, $L$ is the number of hidden neurons, and $g(\cdot)$ is the activation function. The regularised ELM objective is:
\begin{equation}
	\min_{\beta}\; J_{\mathrm{ELM}} = \frac{1}{2}\|\beta\|^2 + \frac{C}{2}\|Y - H\beta\|^2,
	\label{eq:elmridge}
\end{equation}
where $C$ is the regularisation parameter balancing training error and output-weight norm, $Y$ is the target matrix, and $H$ is the hidden-layer output matrix. Following standard ELM theory~\cite{ref33,ref34,ref35}, the optimal output weights are:
\begin{equation}
	\beta^{*} = H^{\dagger} Y,
	\label{eq:betastar}
\end{equation}
where $H^{\dagger}$ is the Moore--Penrose generalised inverse. For row-full-rank $H$:
\begin{equation}
	H^{\dagger} = H^{\mathrm{T}}(H H^{\mathrm{T}})^{-1}.
	\label{eq:rowrank}
\end{equation}
For column-full-rank $H$:
\begin{equation}
	H^{\dagger} = (H^{\mathrm{T}}H)^{-1}H^{\mathrm{T}}.
	\label{eq:colrank}
\end{equation}

KELM employs kernel functions to bypass explicit hidden-layer computation. The dual-form regression output is:
\begin{equation}
	f(x) = g(x)H^{\mathrm{T}}\left(\frac{I}{C} + HH^{\mathrm{T}}\right)^{-1}Y
	= \begin{bmatrix} K(x, x_1) \\ K(x, x_2) \\ \vdots \\ K(x, x_N) \end{bmatrix}^{\mathrm{T}}
	\left(\Omega_{\mathrm{KELM}} + \frac{I}{C}\right)^{-1} Y,
	\label{eq:kelmout}
\end{equation}
where $I \in \mathbb{R}^{N \times N}$ is the identity matrix. The kernel matrix $\Omega_{\mathrm{KELM}}$ is:
\begin{equation}
	\Omega_{\mathrm{KELM}} = HH^{\mathrm{T}}, \qquad \Omega_{\mathrm{KELM},ij} = K(x_i, x_j).
	\label{eq:kernelmat}
\end{equation}

Two activation functions and three kernel functions are adopted in the base-learner pool:
\begin{align}
	\text{Sigmoid activation:}\quad & g(x) = \frac{1}{1 + \exp(-x)}, \label{eq:sig}\\
	\text{Hyperbolic tangent activation:}\quad & g(x) = \frac{e^{x} - e^{-x}}{e^{x} + e^{-x}}, \label{eq:tanh}\\
	\text{Linear kernel:}\quad & K(x_i, x_j) = 1 + x_i^{\mathrm{T}} x_j, \label{eq:lin}\\
	\text{Polynomial kernel:}\quad & K(x_i, x_j) = \left(1 + x_i^{\mathrm{T}} x_j\right)^{d}, \label{eq:poly}\\
	\text{Gaussian (RBF) kernel:}\quad & K(x_i, x_j) = \exp\left(-\frac{\|x_i - x_j\|^2}{\sigma^2}\right). \label{eq:rbf}
\end{align}

In the polynomial kernel of Eq.~\eqref{eq:poly}, the degree $d$ controls nonlinearity. Large $d$ increases overfitting risk, while small $d$ may cause underfitting. In the Gaussian kernel of Eq.~\eqref{eq:rbf}, $\sigma$ controls smoothness. A very small $\sigma$ narrows the effective receptive field and raises overfitting risk, whereas a very large $\sigma$ broadens the response and may suppress nonlinear fitting capacity~\cite{ref40,ref41}.

Hyperparameter selection substantially affects ELM and KELM performance. In this study, kernel types and associated parameters were optimised via grid search combined with $k$-fold cross-validation to ensure stable generalisation. The optimised models form the heterogeneous base-learner pool for the subsequent boosting-based ensemble, where multiple weak learners are dynamically resampled, reweighted and aggregated to improve monthly rainfall forecasting accuracy.

\subsection{Dynamic Bootstrap-Weighted Ensemble Framework for Monthly Rainfall Prediction}
\label{subsec:dbw}

AdaBoost regression adapts the boosting framework to continuous regression tasks by iteratively training and combining weak learners based on their predictive performance~\cite{ref45}. All training samples receive equal initial weights. In each boosting round, a weak regressor is trained on the full training dataset, and sample errors are measured under the current weight distribution. Samples with large residuals receive higher weights in subsequent rounds, while those with small residuals are down-weighted. The weighted error of each weak model determines its contribution to the final ensemble~\cite{ref43}. Through iterative weight updates, the model progressively focuses on poorly fitted samples, improving overall accuracy and generalisation~\cite{ref44}. However, because every weak learner is retrained on the complete training set, the increasingly skewed weight distribution is imposed on all subsequent learners, and extreme samples tend to be overemphasised in later iterations.

Monthly rainfall time series exhibit strong nonlinearity and nonstationarity. To address these characteristics, this study proposes the Dynamic Bootstrap-Weighted Ensemble Extreme Learning Machine (DBW-ELM), which integrates bootstrap resampling with adaptive boosting. Unlike conventional bagging algorithms that use fixed data partitions, DBW-ELM adopts a dynamic resampling strategy: the training-subset composition changes across iterations according to the historical performance of previous weak learners. Unlike AdaBoost regression, in which every weak learner is retrained on the full training set, each DBW-ELM learner is trained only on a bootstrap subset drawn from the current weight distribution. Because the subset is recomposed stochastically in every round, no single sample---however heavily weighted---can dominate the training of any individual learner, and the influence of extreme observations is bounded while persistently difficult samples still receive sustained attention. This design mitigates the error-amplification problem of full-set retraining and reduces systematic prediction bias.

Five structurally heterogeneous ELM-based models form the weak learner pool:
\begin{equation}
	\mathcal{P} = \{\text{ELM-Sigmoid},\ \text{ELM-Tanh},\ \text{KELM-Linear},\ \text{KELM-Polynomial},\ \text{KELM-RBF}\}.
	\label{eq:pool}
\end{equation}
This pool includes two standard ELMs with Sigmoid and Tanh activations and three kernel ELMs with linear, polynomial and RBF kernels. Structural diversity from different activation functions and kernel mappings enriches the representational capacity of the base models.

\begin{figure*}[ht]
	\centering
	\includegraphics[width=0.85\textwidth,height=0.80\textwidth]{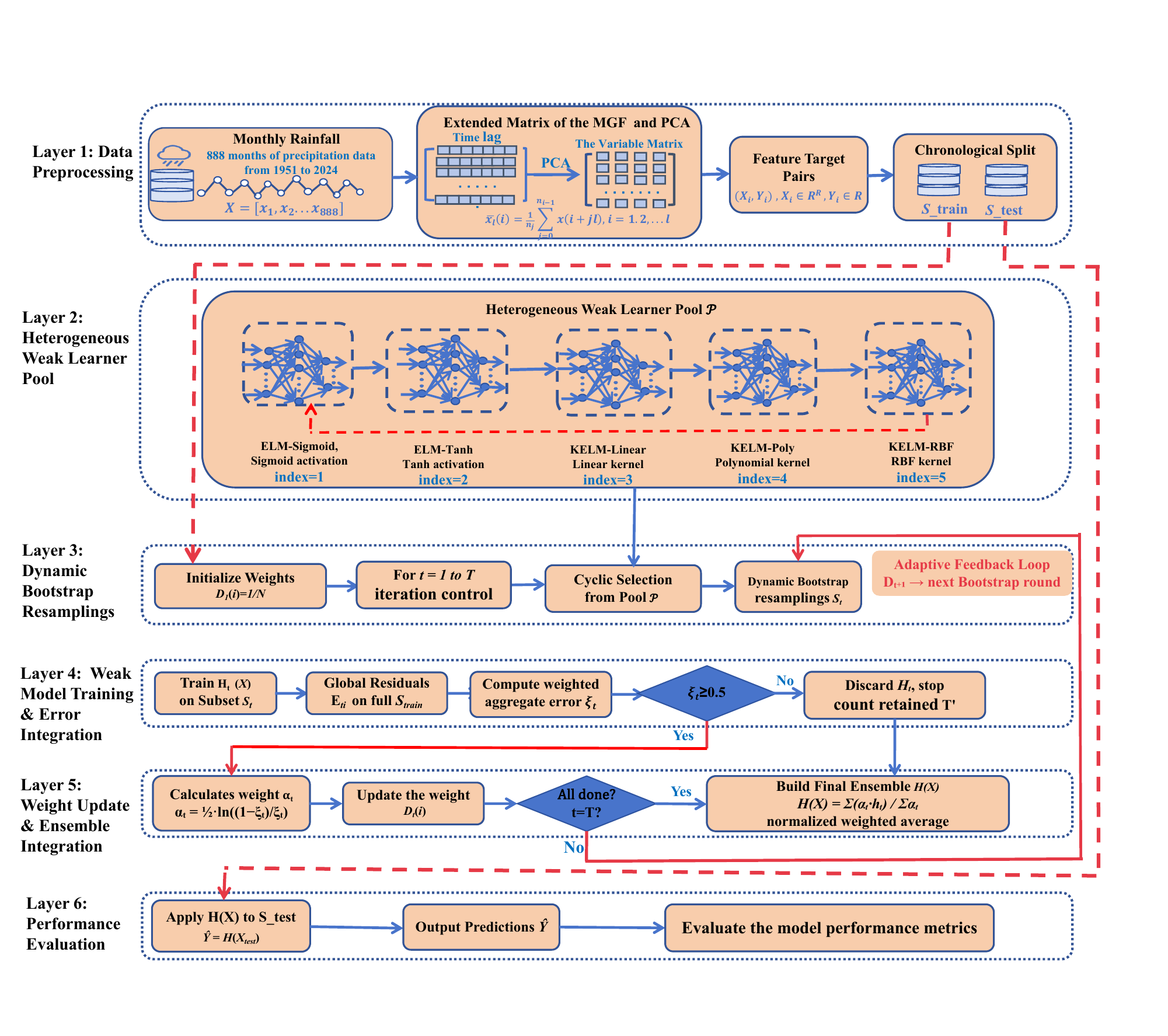}
	\caption{Framework of the proposed dynamic bootstrap-weighted ensemble extreme learning machine.}
	\label{fig:framework}
\end{figure*}

The overall DBW-ELM framework consists of six functional layers, as shown in Fig.~\ref{fig:framework}. The first layer preprocesses the original monthly rainfall series using MGF and PCA. MGF extracts implicit periodic patterns, while PCA reduces dimensionality and retains dominant variance. The processed feature-target pairs $(\mathbf{X}_i, Y_i)$ are divided chronologically into a training set and a testing set, so that model calibration precedes evaluation in temporal order.

The second layer constructs the heterogeneous five-model weak learner pool, from which base models are selected cyclically during boosting. This round-robin selection ensures balanced usage of all variants. The third layer performs dynamic bootstrap resampling. At each iteration $t$, a temporary training subset $S_t$ is generated via weighted sampling with replacement from $S_{\mathrm{train}}$ based on the current weight distribution $D_t(i)$. This mechanism prioritises samples with large historical residuals.

The fourth layer trains the selected ELM on the bootstrap subset $S_t$. Normalised relative errors $E_{ti}$ are computed over the full training set, and the weighted error $\xi_t$ of the current weak learner is derived. If $\xi_t \geq 0.5$, the learner is considered invalid and discarded via early stopping to prevent degradation of ensemble performance.

If the early-stopping criterion is not triggered, the fifth layer computes the contribution weight $\alpha_t$ of the current weak learner and updates all sample weights using $\beta_t^{1-E_{ti}}$. After all valid iterations, the final ensemble predictor $H(\mathbf{X})$ is constructed via normalised weighted fusion. The sixth layer evaluates the trained ensemble on the test set. The closed-loop weight-update mechanism linking the fifth layer and the resampling layer forms the adaptive core of the algorithm.

The processed $R$-dimensional feature vectors $\mathbf{X}_i \in \mathbb{R}^{R}$ and corresponding rainfall observations $Y_i \in \mathbb{R}$ constitute the full dataset $S = \{(\mathbf{X}_i, Y_i)\}_{i=1}^{N}$. The dataset is chronologically split into a training set $S_{\mathrm{train}}$ and a testing set $S_{\mathrm{test}}$, ensuring that the testing samples always postdate the training samples and that evaluation reflects forecasting of future, unseen observations.

The algorithmic procedure is formalised below.

\paragraph{Input:}
\begin{itemize}
	\item Training set $S_{\mathrm{train}} = \{(\mathbf{X}_i, Y_i)\}_{i=1}^{N}$, where $\mathbf{X}_i \in \mathbb{R}^{R}$ and $Y_i \in \mathbb{R}$;
	\item Testing set $S_{\mathrm{test}} = \{(\mathbf{X}_j^{\mathrm{test}}, Y_j^{\mathrm{test}})\}_{j=1}^{N_{\mathrm{test}}}$;
	\item Weak learner pool $\mathcal{P}$ defined in Eq.~\eqref{eq:pool};
	\item Maximum boosting rounds $T$;
	\item Bootstrap sample size $N$, drawn with replacement from $S_{\mathrm{train}}$.
\end{itemize}

\paragraph{Output:}
\begin{itemize}
	\item Final ensemble regressor $H(\mathbf{X})$;
	\item Test-set performance metrics.
\end{itemize}

\paragraph{Step 1: Weight Initialization} All training samples receive uniform initial weights:
\begin{equation}
	D_1(i) = \frac{1}{N}, \quad i = 1, 2, \cdots, N.
	\label{eq:d1}
\end{equation}

\begin{figure*}[ht]
	\centering
	\includegraphics[width=0.70\textwidth,height=0.45\textwidth]{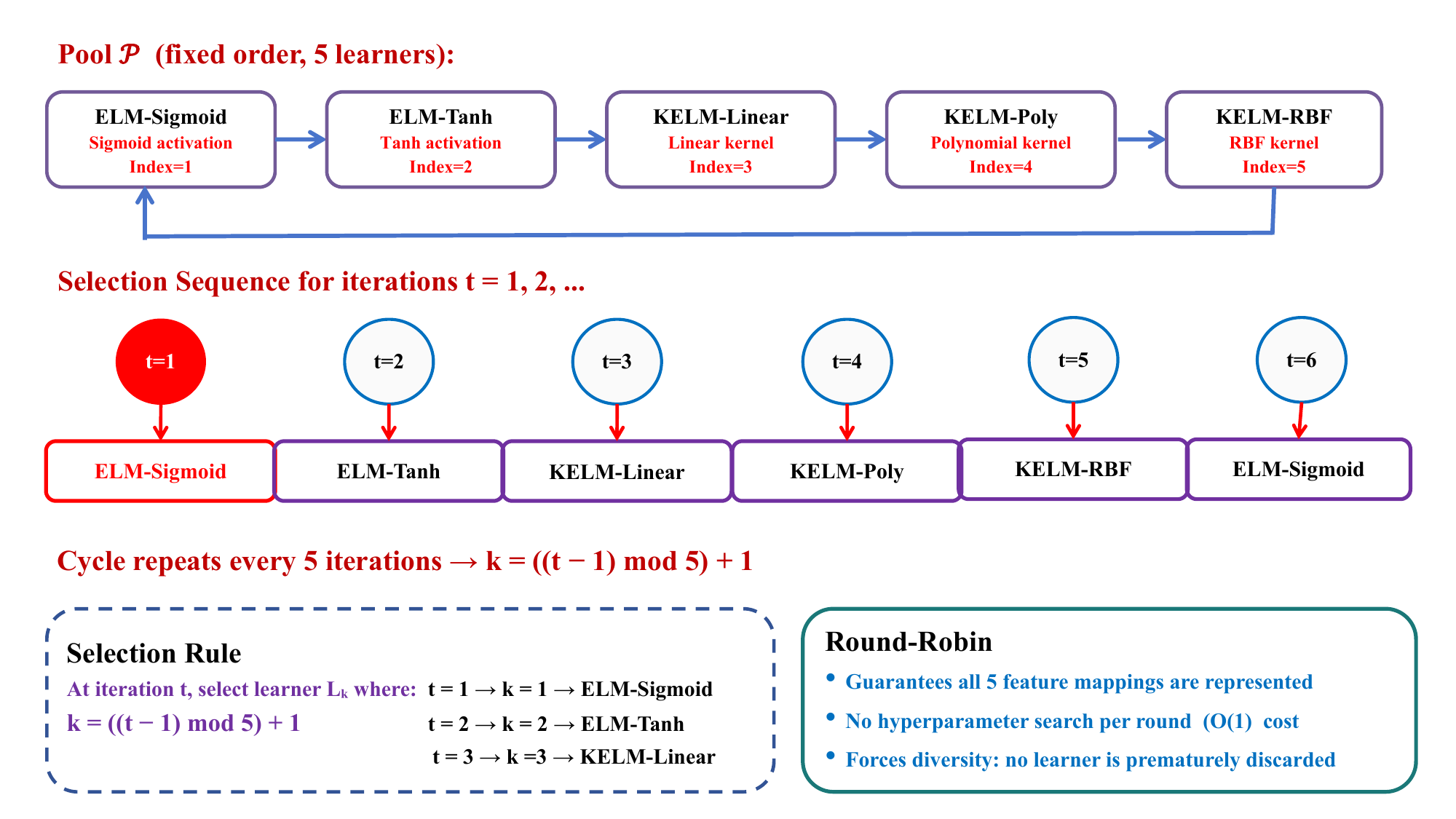}
	\caption{Round-robin cyclic selection from the weak learner pool $\mathcal{P}$.}
	\label{fig:roundrobin}
\end{figure*}

\paragraph{Step 2: Iterative Boosting Procedure} The following sub-steps (a)--(h) are executed for $t = 1, 2, \cdots, T$:

\paragraph{(a) Select the Base Learner} Base learners are selected cyclically in a round-robin order: ELM-Sigmoid $\to$ ELM-Tanh $\to$ KELM-Linear $\to$ KELM-Polynomial $\to$ KELM-RBF $\to$ repeat, as shown in Fig.~\ref{fig:roundrobin}. This cyclic scheme provides diverse feature mappings and eliminates the need for per-iteration hyperparameter tuning.

\paragraph{(b) Generate the Bootstrap Subset} A temporary subset $S_t$ is constructed by $N$ independent draws with replacement from $S_{\mathrm{train}}$. The selection probability for sample $i$ is $D_t(i)$. Thus, samples with large residuals from prior rounds are more likely to be selected.

\paragraph{(c) Train the Weak Regressor} The selected ELM is trained exclusively on $S_t$, yielding $h_t(\mathbf{X})$.

\paragraph{(d) Evaluate Global Residuals} The trained model is applied to the full training set, and the normalised absolute residual for each sample is:
\begin{equation}
	E_{ti} = \frac{|Y_i - h_t(\mathbf{X}_i)|}{\max_{1 \leq j \leq N} |Y_j - h_t(\mathbf{X}_j)|}, \quad i = 1, \cdots, N.
	\label{eq:eti}
\end{equation}
This normalisation bounds residuals in $[0, 1]$ and ensures consistent error scaling across different base models. If all residuals are zero, all $E_{ti}$ are set to zero.

\paragraph{(e) Compute the Weighted Aggregate Error} The overall weighted error of the current weak learner is:
\begin{equation}
	\xi_t = \sum_{i=1}^{N} D_t(i) \cdot E_{ti}.
	\label{eq:xi}
\end{equation}

\paragraph{(f) Termination Check} If $\xi_t \geq 0.5$, the weak learner performs no better than a trivial constant predictor, and its fusion weight would be non-positive. The learner is discarded, boosting terminates early, and the algorithm proceeds to Step~3 using only previously validated models.

\paragraph{(g) Compute the Model Contribution Weight} For valid rounds with $\xi_t < 0.5$, the ensemble coefficient is:
\begin{equation}
	\alpha_t = \frac{1}{2} \ln\left( \frac{1 - \xi_t}{\xi_t} \right).
	\label{eq:alpha}
\end{equation}

\paragraph{(h) Update the Sample Distribution} The shrinkage factor is $\beta_t = \xi_t / (1 - \xi_t)$. Sample weights are updated as:
\begin{equation}
	D_{t+1}(i) = \frac{ D_t(i) \cdot \beta_t^{1 - E_{ti}} }{ Z_t }, \quad i = 1, \cdots, N,
	\label{eq:weightupdate}
\end{equation}
where the normalisation constant is:
\begin{equation}
	Z_t = \sum_{i=1}^{N} D_t(i) \cdot \beta_t^{1 - E_{ti}}.
	\label{eq:zt}
\end{equation}
This ensures $\sum_{i=1}^{N} D_{t+1}(i) = 1$. Since $\beta_t \in (0, 1)$, poorly predicted samples ($E_{ti} \approx 1$) retain high weights, while well-predicted samples ($E_{ti} \approx 0$) are attenuated. Subsequent weak learners are thus directed toward the most difficult instances.

\paragraph{Step 3: Construction of the Final Ensemble} Let $T'$ be the number of valid weak learners retained after full iterations or early stopping. The final ensemble is:
\begin{equation}
	H(\mathbf{X}) = \frac{ \sum_{t=1}^{T'} \alpha_t \cdot h_t(\mathbf{X}) }{ \sum_{t=1}^{T'} \alpha_t }.
	\label{eq:finalH}
\end{equation}
The normalised weighting preserves the original scale of the rainfall observations.

\paragraph{Step 4: Model Performance Evaluation} The trained ensemble produces predictions for both the training and testing sets. In-sample errors indicate how well the model captures the underlying patterns; out-of-sample errors quantify generalisation performance on unseen monthly rainfall data.

In summary, the proposed DBW-ELM framework incorporates three core innovations: (i) a dynamic bootstrap resampling mechanism that adaptively generates training subsets biased toward underfitted samples; (ii) a heterogeneous pool of five ELM-based weak regressors that enhances structural diversity; and (iii) a regression-tailored boosting procedure based on the relative error metric $E_{ti} \in [0,1]$ and the weight-update rule $\beta_t^{1-E_{ti}}$. The closed-loop feedback architecture---where updated sample weights guide subsequent resampling---is the adaptive core of the algorithm. The experimental setup, comparative models and detailed results are presented in the following sections.

\section{Experimental Setup and Parameter Configuration}
\label{sec:setup}

All experiments were run in MATLAB R2019a (MathWorks, Natick, MA, USA) on a workstation equipped with an Intel Xeon E5-2680 v4 processor (2.4 GHz) and 128 GB of RAM. The XGBoost and LSTM models were implemented in Python 3.8 using the XGBoost (v1.5.0) and TensorFlow (v2.8.0) libraries, respectively. All prediction results were imported into MATLAB for unified metric computation.

\subsection{Study Area and Data Description}
\label{subsec:area}

\begin{figure}[htbp]
	\centering
	\includegraphics[width=0.95\textwidth,height=0.45\textwidth]{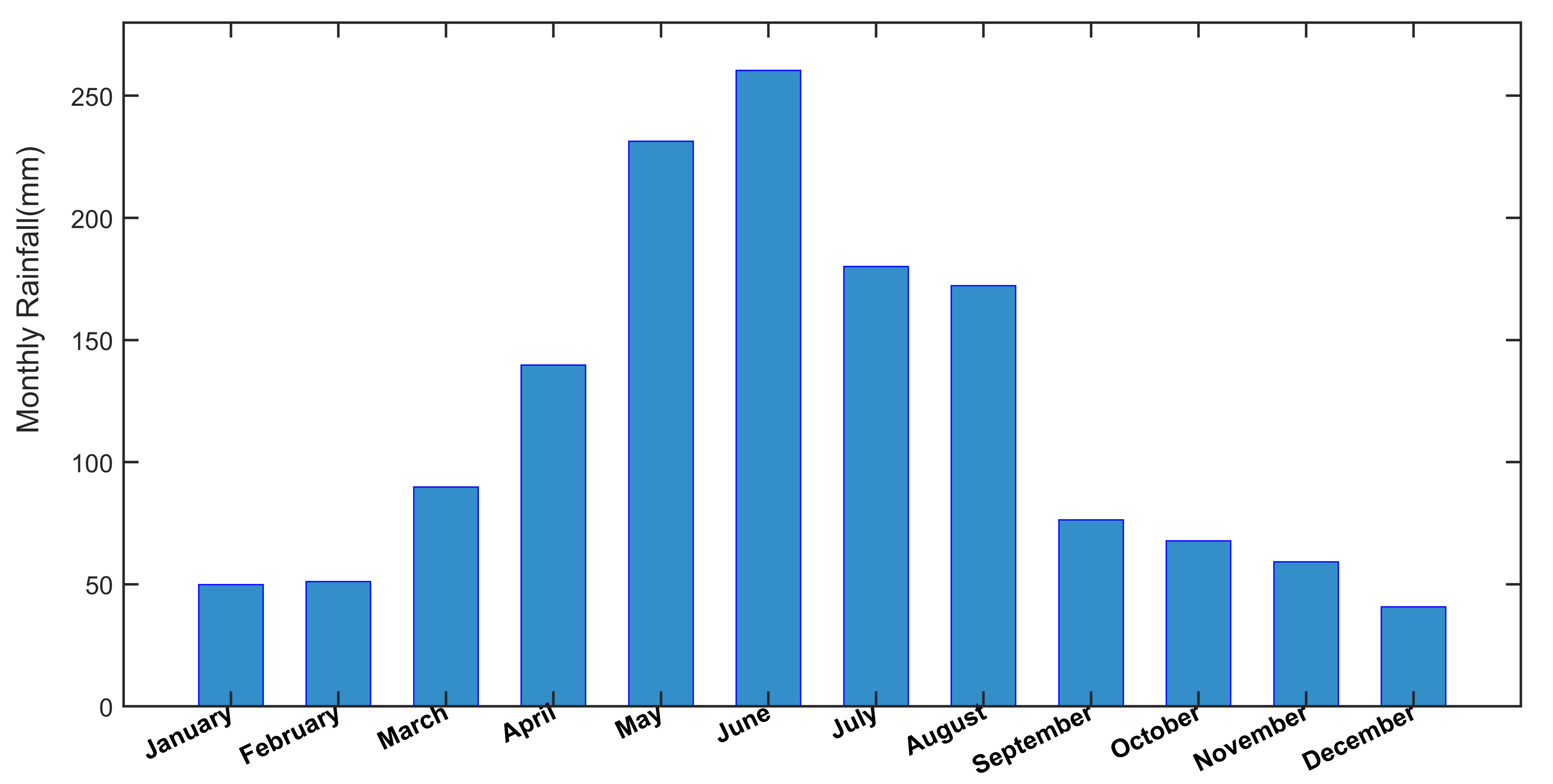}
	\caption{Mean monthly rainfall in Liuzhou (1951--2024).}
	\label{fig:climatology}
\end{figure}

Liuzhou is situated in the southwestern part of Guangxi, China, and exhibits a typical subtropical monsoon climate, with an average annual rainfall of approximately 1,522.3 mm. Based on records from 24 stations within the meteorological station network of the Liuzhou Meteorological Bureau, this study collected historical monthly rainfall data spanning from 1951 to 2024. Fig.~\ref{fig:climatology} illustrates the mean monthly rainfall climatology over the 1951--2024 period. The annual cycle exhibits a single peak in June. Monthly rainfall records for the Guilin and Nanning stations, obtained from the same meteorological network and spanning the same 1951--2024 period, were used to examine the transferability of the proposed framework.

For consistency across all models, identical preprocessing and a fixed chronological split were adopted. The MGF was applied with a maximum candidate period $m = \lfloor 816/2 \rfloor = 408$ months, and PCA retained $R = 32$ components that cumulatively explained 85\% of the total variance. The resulting 32 principal components were used as the independent variables for model construction, providing a standardised input space for all competing forecasting models. The first 816 months (January 1951--December 2018) constitute the training set $S_{\mathrm{train}}$ for parameter calibration, and the remaining 72 months (January 2019--December 2024) form the independent test set $S_{\mathrm{test}}$ for out-of-sample evaluation. Hyperparameters for all models were selected via grid search combined with 5-fold cross-validation on $S_{\mathrm{train}}$.

\subsection{Base-Learner Configuration}
\label{subsec:baseconfig}

The hyperparameters of the five pool members were tuned individually through 5-fold cross-validation on the training set, minimising the average RMSE across validation folds:
\begin{itemize}
	\item ELM-Sigmoid: hidden neurons $L \in \{10, 20, 50, 100, 150, 200\}$, optimal $L = 150$;
	\item ELM-Tanh: hidden neurons $L \in \{10, 20, 50, 100, 150, 200\}$, optimal $L = 200$;
	\item KELM-Linear: regularisation parameter $C \in \{10^{-3}, \ldots, 10^{3}\}$, optimal $C = 10^{2}$;
	\item KELM-Polynomial: $C \in \{10^{-3}, \ldots, 10^{3}\}$, degree $d \in \{2, 3, 4, 5\}$, optimal $C = 10$, $d = 3$;
	\item KELM-RBF: $C \in \{10^{-3}, \ldots, 10^{3}\}$, kernel width $\sigma \in \{0.1, 0.5, 1, 2, 5, 10\}$, optimal $C = 10^{2}$, $\sigma = 2$.
\end{itemize}
These tuned variants constitute the heterogeneous pool $\mathcal{P}$ and provide the base learners for the ensemble models.

\subsection{Ablation Benchmarks}
\label{subsec:ablation}

Two ablation models were constructed to isolate the core innovations of the proposed DBW-ELM method.

\textbf{ELM-AdaBoost.} This baseline uses a homogeneous AdaBoost ensemble with a fixed ELM-Sigmoid architecture ($L = 150$) as the weak learner across all boosting rounds. The standard AdaBoost.R2 weight-update rule was adopted, and each base learner was trained on the full training set $S_{\mathrm{train}}$ without bootstrap resampling~\cite{ref45}. The maximum boosting rounds were set to $T = 50$, with early termination whenever $\xi_t \geq 0.5$. Comparing DBW-ELM against this baseline reveals the combined effect of dynamic bootstrap resampling and the heterogeneous learner pool.

\textbf{Voting-ELM.} The five ELM variants from the pool $\mathcal{P}$ were trained individually on $S_{\mathrm{train}}$ with their respective optimal hyperparameters. Their predictions were combined through uniform averaging ($w_k = 1/5$), without iterative weight optimisation~\cite{ref46}. This configuration tests whether the residual-driven weighting strategy of boosting outperforms conventional static ensemble averaging.

\subsection{External State-of-the-Art Benchmarks}
\label{subsec:external}

Two representative time-series prediction models were adopted as external benchmarks.

\textbf{XGBoost.} A gradient-boosting model was implemented with decision trees as base learners. A grid search was performed over the learning rate $\in \{0.01, 0.05, 0.1\}$, the maximum tree depth $\in \{3, 6, 9\}$, and the number of estimators $\in \{50, 100, 200\}$. The optimal combination (learning rate 0.1, maximum depth 6, and 50 estimators) was selected through 5-fold cross-validation. Early stopping was applied if the validation RMSE showed no improvement over ten consecutive iterations~\cite{ref47}.

\textbf{LSTM.} A two-layer recurrent LSTM network was built for sequential prediction, containing 64 and 32 hidden units in the first and second layers, respectively, followed by a fully connected output layer. A dropout rate of 0.2 was applied between adjacent LSTM layers to alleviate overfitting~\cite{ref48}. The network was trained for 200 epochs using the Adam optimizer with a learning rate of 0.001 and a batch size of 32. Training samples were generated from the PCA-reduced features with a sliding window length of 12, forming the input--output structure $\{X_{t-11}, \ldots, X_t\} \to Y_t$.

\subsection{Proposed DBW-ELM Model}
\label{subsec:dbwconfig}

The DBW-ELM framework adopted the heterogeneous weak-learner pool $\mathcal{P}$ defined in Eq.~\eqref{eq:pool}, with the hyperparameters of each base learner fixed at the optimal values identified above and unchanged throughout ensemble construction. At each boosting iteration $t$, one base learner was selected from the pool following the round-robin rule. A bootstrap subset $S_t$ was generated via $N$ weighted draws with replacement from $S_{\mathrm{train}}$, with selection probabilities governed by the current distribution $D_t(i)$. The chosen base learner was trained on $S_t$, and its normalised residuals $E_{ti}$ were evaluated on the full training set. The weighted error $\xi_t$ and learner weight $\alpha_t$ were then computed according to Eqs.~\eqref{eq:xi} and~\eqref{eq:alpha}. Boosting terminated early if $\xi_t \geq 0.5$; otherwise, sample weights were updated via Eq.~\eqref{eq:weightupdate}. The maximum number of boosting rounds was set to $T = 50$ (retaining $T' = 47$ valid learners). The tuned hyperparameters of all models are summarised in Table~\ref{tab:params}.

\begin{table}[htbp]
	\centering
	\caption{Optimal Hyperparameters for All Models}
	\label{tab:params}
	\begin{tabular}{l|l}
		\hline
		\textbf{Model} & \textbf{Optimal Parameters} \\
		\hline
		ELM-Sigmoid & $L = 150$ \\
		ELM-Tanh & $L = 200$ \\
		KELM-Linear & $C = 10^2$ \\
		KELM-Polynomial & $C = 10$, $d = 3$ \\
		KELM-RBF & $C = 10^2$, $\sigma = 2$ \\
		ELM-AdaBoost & ELM-Sigmoid ($L = 150$), $T = 50$ \\
		Voting-ELM & Pool $\mathcal{P}$, uniform averaging \\
		XGBoost & Learning rate 0.1, max depth 6, 50 trees \\
		LSTM & 2 layers (64/32 units), dropout 0.2, 200 epochs \\
		DBW-ELM & Pool $\mathcal{P}$, $T = 50$ (early stop at $T' = 47$) \\
		\hline
	\end{tabular}
\end{table}

\section{Evaluation Metrics}
\label{sec:metrics}

After training, predictions were generated for both the training and testing subsets, and evaluation metrics were computed separately for training-set fitting error and testing-set generalisation error. Five standard metrics were used to compare the predictive performance of the models: root mean square error (RMSE), mean absolute error (MAE), the coefficient of determination ($R^2$), the Nash--Sutcliffe efficiency (NSE), and Willmott's index of agreement (WI)~\cite{ref49,ref51}. MAPE was not adopted because near-zero monthly totals in the observed records make percentage errors unstable and uninformative~\cite{ref50}. These metrics are widely used in hydrological time-series forecasting studies~\cite{ref52,ref53}.

RMSE penalises large prediction residuals:
\begin{equation}
	\mathrm{RMSE} = \sqrt{\frac{1}{n}\sum_{i=1}^{n}(y_i-\hat{y}_i)^2},
	\label{eq:rmse}
\end{equation}
where $n$ denotes the sample size of the dataset under consideration ($n = n_{\mathrm{tr}}$ for training-set fitting and $n = n_{\mathrm{te}}$ for testing-set generalisation), $y_i$ is the observed rainfall value, and $\hat{y}_i$ is the model-predicted value.

MAE quantifies the average magnitude of absolute forecasting errors:
\begin{equation}
	\mathrm{MAE} = \frac{1}{n}\sum_{i=1}^{n}|y_i-\hat{y}_i|.
	\label{eq:mae}
\end{equation}

The coefficient of determination ($R^2$) is computed as the squared Pearson correlation between observed and predicted rainfall values:
\begin{equation}
	R^2 = \left( \frac{ \sum_{i=1}^n (y_i - \bar{y})(\hat{y}_i - \bar{\hat{y}}) }{ \sqrt{ \sum_{i=1}^n (y_i - \bar{y})^2 \sum_{i=1}^n (\hat{y}_i - \bar{\hat{y}})^2 } } \right)^2,
	\label{eq:r2}
\end{equation}
where $\bar{y}$ and $\bar{\hat{y}}$ are the mean observed and mean predicted values, respectively.

RMSE and MAE are absolute error metrics, for which lower values indicate smaller deviations between observed and predicted rainfall. As an explanatory indicator, $R^2$ ranges from 0 to 1, with higher values indicating that the model better captures the nonlinear evolutionary trends of monthly precipitation sequences.

However, these three statistical metrics rely primarily on linear correlations between observed and predicted values, making them susceptible to extreme outliers, and they lack sensitivity to additive and proportional discrepancies between forecasts and observations. To provide a more comprehensive evaluation, two additional hydrological indicators were adopted: the Nash--Sutcliffe efficiency (NSE, $-\infty \leq \mathrm{NSE} \leq 1$) and Willmott's index of agreement (WI, $0 \leq \mathrm{WI} \leq 1$):
\begin{equation}
	\mathrm{NSE} = 1-\frac{\sum_{i=1}^{n} (y_{i}-\hat{y}_{i})^{2}}{\sum_{i=1}^{n}( y_{i}-\bar{y})^{2}},
	\label{eq:nse}
\end{equation}
\begin{equation}
	\mathrm{WI} = 1- \left[ \frac{\sum_{i=1}^{n} (y_{i}-\hat{y}_{i})^{2}}{\sum_{i=1}^{n}\left(|y_{i}-\bar{y}|+| \hat{y}_{i}-\bar{y}|\right)^{2}} \right],
	\label{eq:wi}
\end{equation}
where $n$ follows the same definition as in the RMSE equation.

NSE is a widely accepted metric for validating the simulation capability of hydrological forecasting models. An NSE value close to 1 indicates optimal predictive performance and high model reliability; a value near 0 means the model performs comparably to the mean of the observed data; models with NSE below 0 are considered unreliable for practical forecasting applications~\cite{ref54}. Unlike conventional linear indicators such as $R^2$, WI is more sensitive to subtle deviations between observations and predictions: it ranges from 0 to 1, where 1 represents perfect agreement and values approaching 0 indicate substantial predictive deviations~\cite{ref55}. In practice, WI is commonly combined with RMSE and NSE to enable multi-criteria model evaluation, reducing the risk of bias from single-metric assessment~\cite{ref56}.

\section{Analysis of the Results}
\label{sec:res}

After the hyperparameters of each model had been tuned, the resulting models were evaluated on the 816 training samples and the 72 held-out testing samples to compare the fitting and forecasting performance of the proposed DBW-ELM with four benchmark models: ELM-AdaBoost, Voting-ELM, XGBoost, and LSTM. Prior to model training, all variables were normalised to the range $[0,1]$ using the minimum and maximum values of the training set. This section first examines the fitting behaviour on the training subset and then assesses generalisation on the testing subset.

\subsection{Fitting performance on the training subset}
\label{subsec:fit}

\begin{figure}[htbp]
	\centering
	\includegraphics[width=0.64\textwidth,height=0.20\textheight]{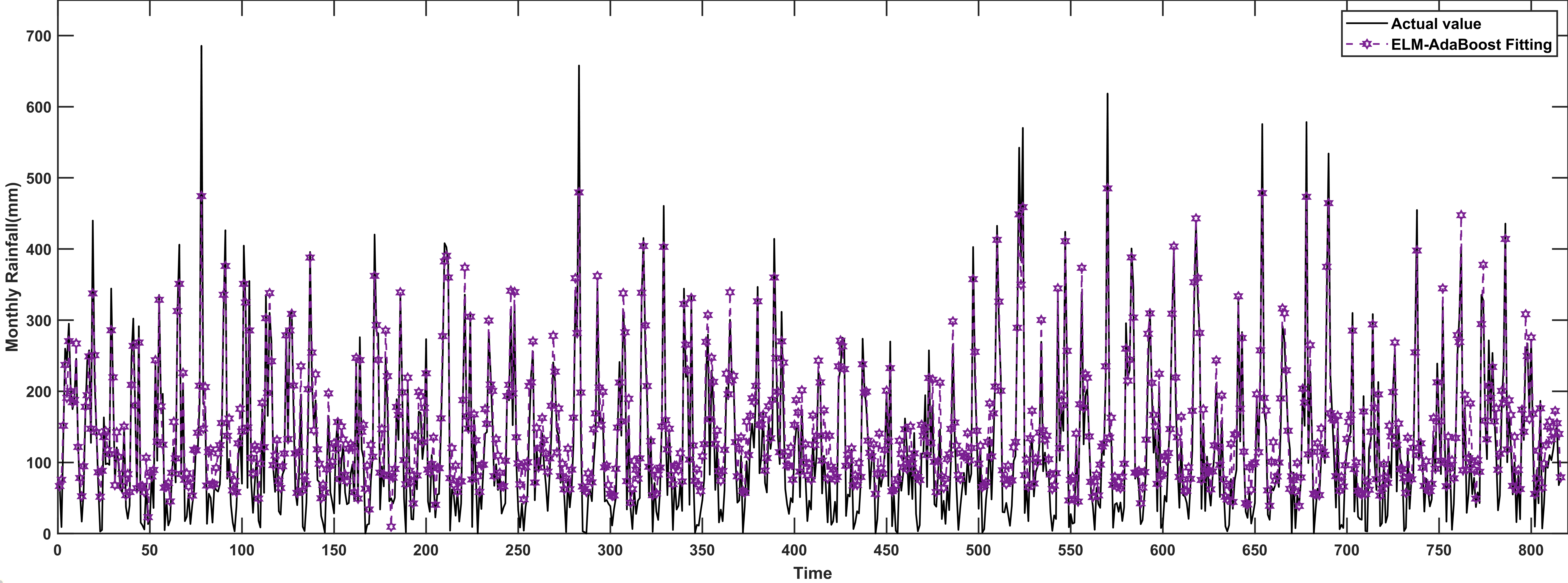}
	\hspace{0.01\textwidth}
	\includegraphics[width=0.30\textwidth,height=0.20\textheight]{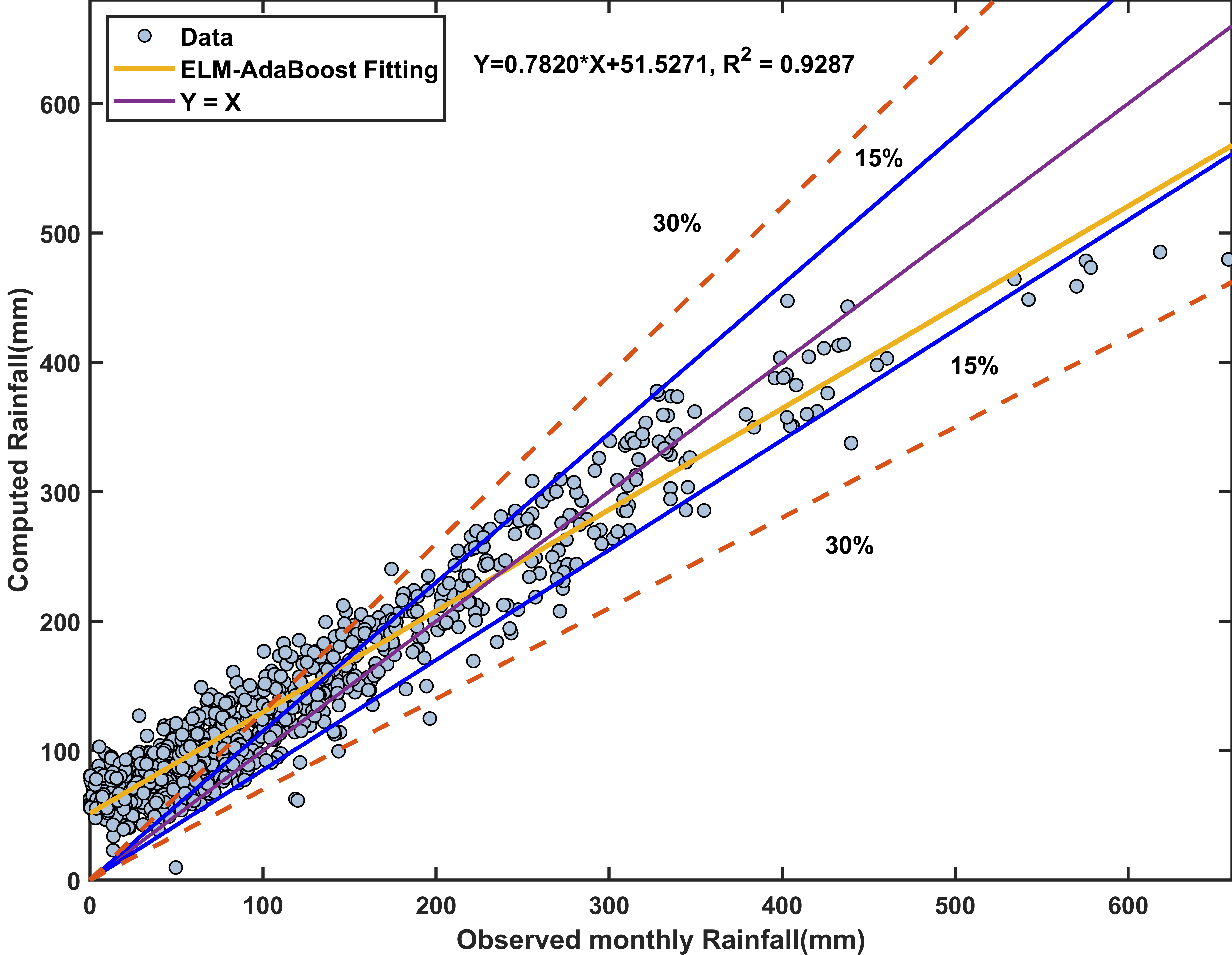}
	\caption{Fitting performance of ELM-AdaBoost on the training subset. Left: time-series comparison; Right: scatter plot with deviation bounds.}
	\label{fig:fitadaboost}
\end{figure}

Fig.~\ref{fig:fitadaboost} presents the fitting performance of ELM-AdaBoost on the 816 training samples. In the left panel, the fitted series (purple stars) closely tracks the observed monthly rainfall (black line), although several high-rainfall peaks are underestimated. The right panel shows the corresponding scatter plot of predicted versus observed values: the purple line denotes perfect agreement ($Y = X$), the yellow line is the fitted regression ($Y = 0.7820X + 51.5271$, $R^2 = 0.9287$), the blue solid lines mark the $\pm 15\%$ deviation bounds, and the orange dashed lines mark the $\pm 30\%$ bounds. Most points fall within the $\pm 15\%$ band. The slope below unity together with the positive intercept indicates a systematic bias toward underestimating heavy rainfall and overestimating light rainfall.

\begin{figure}[htbp]
	\centering
	\includegraphics[width=0.64\textwidth,height=0.20\textheight]{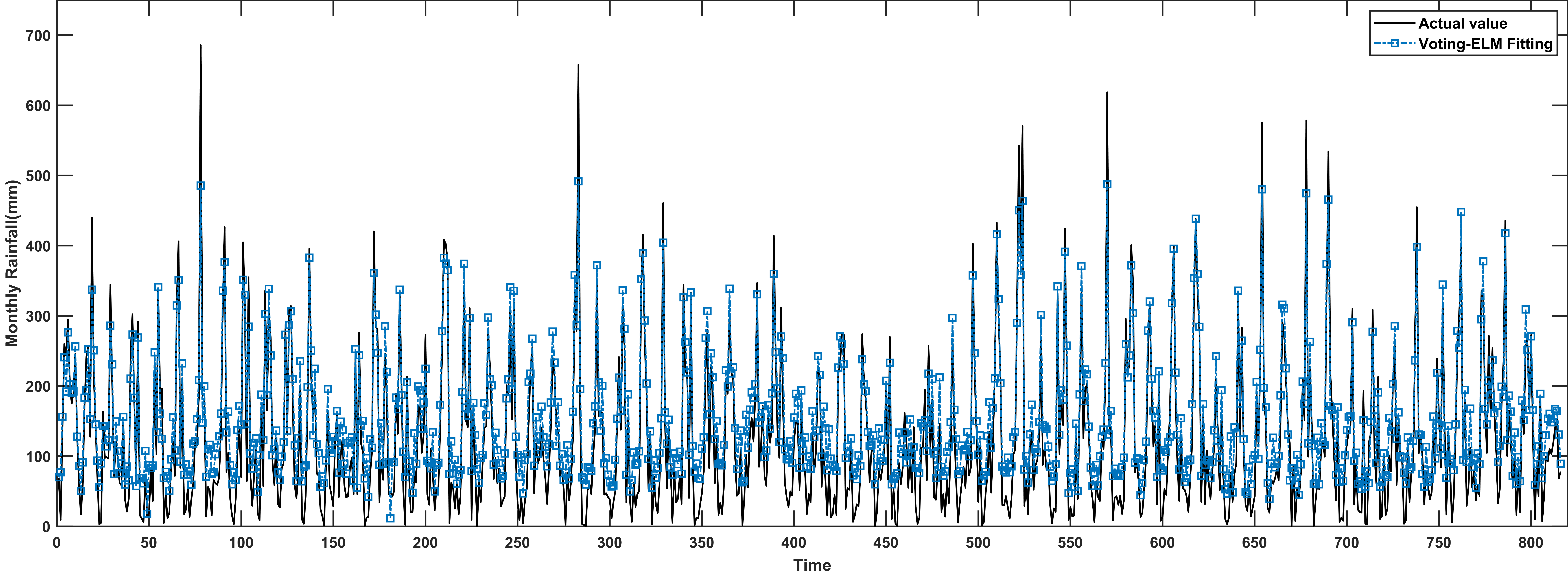}
	\hspace{0.01\textwidth}
	\includegraphics[width=0.30\textwidth,height=0.20\textheight]{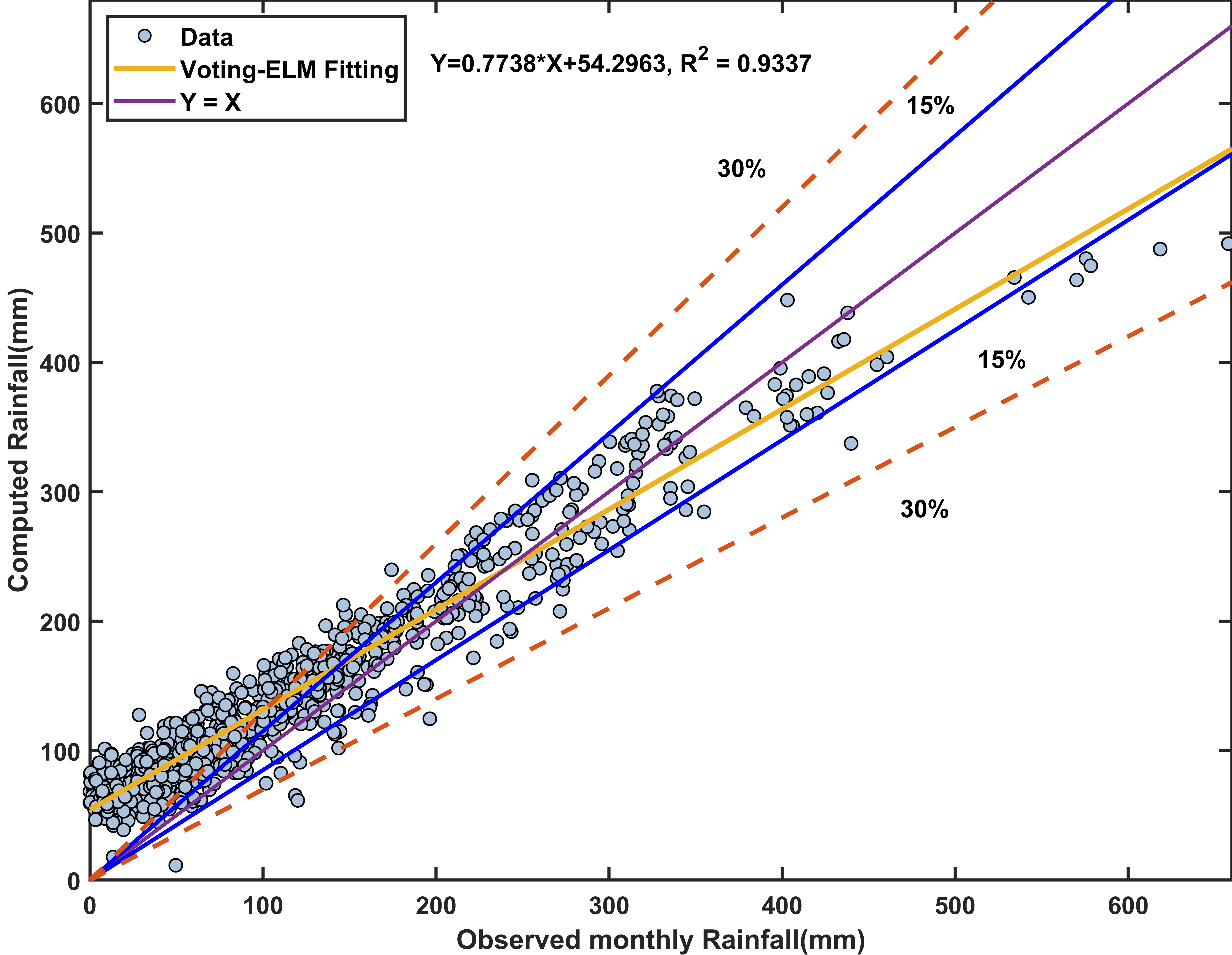}
	\caption{Fitting performance of Voting-ELM on the training subset. Left: time-series comparison; Right: scatter plot with deviation bounds.}
	\label{fig:fitvoting}
\end{figure}

Fig.~\ref{fig:fitvoting} presents the fitting performance of Voting-ELM on the 816 training samples. The fitted series (blue triangles) reproduces the overall pattern of the observed rainfall but likewise underestimates several high peaks. In the scatter plot, the regression line $Y = 0.7738X + 54.2963$ ($R^2 = 0.9337$) shows a distribution of points similar to that of ELM-AdaBoost: most lie within the $\pm 15\%$ band, while the sub-unity slope and positive intercept again reveal a tendency to underestimate high rainfall and overestimate low rainfall. Voting-ELM thus performs comparably to ELM-AdaBoost, attaining a slightly higher $R^2$ but a similar degree of peak underestimation.

\begin{figure}[htbp]
	\centering
	\includegraphics[width=0.64\textwidth,height=0.20\textheight]{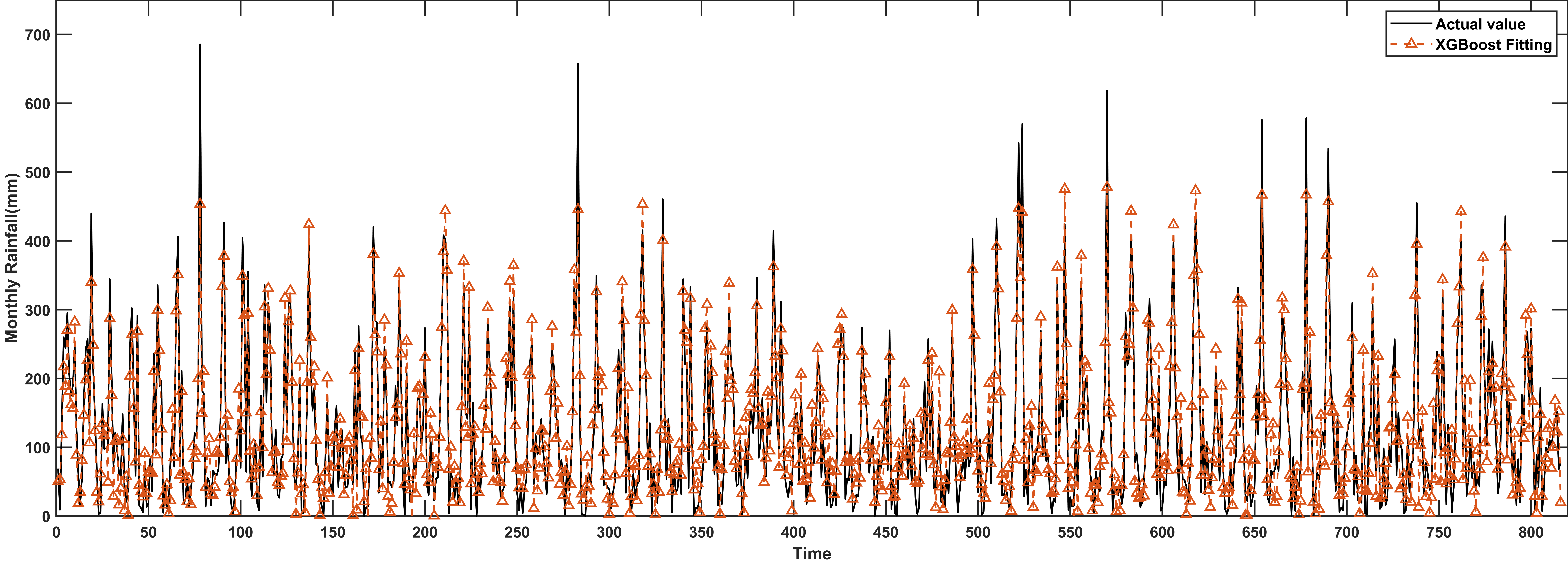}
	\hspace{0.01\textwidth}
	\includegraphics[width=0.30\textwidth,height=0.20\textheight]{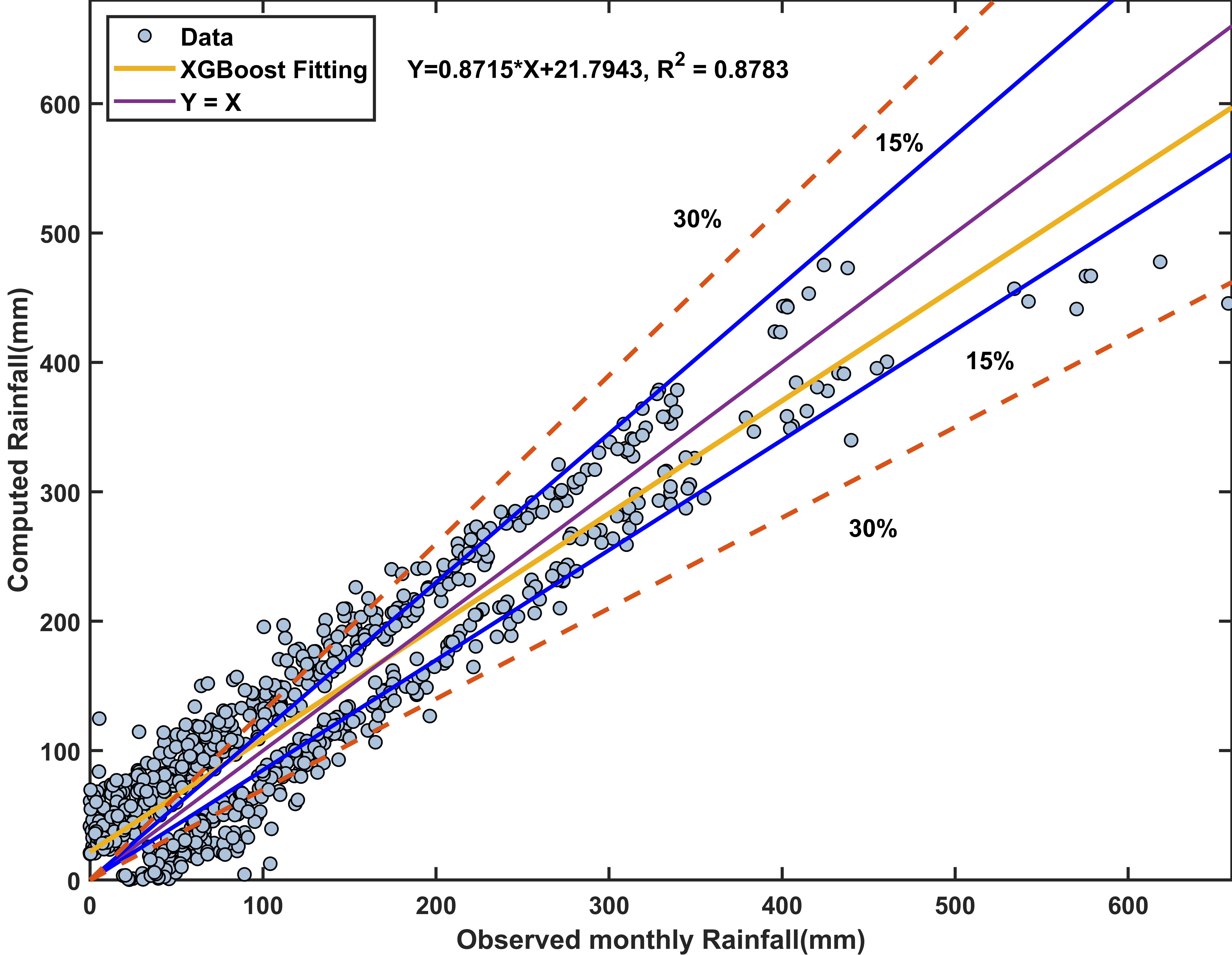}
	\caption{Fitting performance of XGBoost on the training subset. Left: time-series comparison; Right: scatter plot with deviation bounds.}
	\label{fig:fitxgb}
\end{figure}

Fig.~\ref{fig:fitxgb} presents the fitting performance of XGBoost. The fitted series (orange triangles) fluctuates more strongly around the observed values, showing both overestimation and underestimation at high-rainfall peaks. The regression line in the scatter plot, $Y = 0.8715X + 21.7943$ ($R^2 = 0.8783$), has the slope closest to unity among the four benchmark models but the lowest coefficient of determination. Most points fall within the $\pm 15\%$ band, with a few lying between the $\pm 15\%$ and $\pm 30\%$ bounds. Overall, XGBoost captures the main temporal pattern of the training data with acceptable accuracy, although its fit is visibly less stable than that of the ELM ensembles.

\begin{figure}[htbp]
	\centering
	\includegraphics[width=0.64\textwidth,height=0.20\textheight]{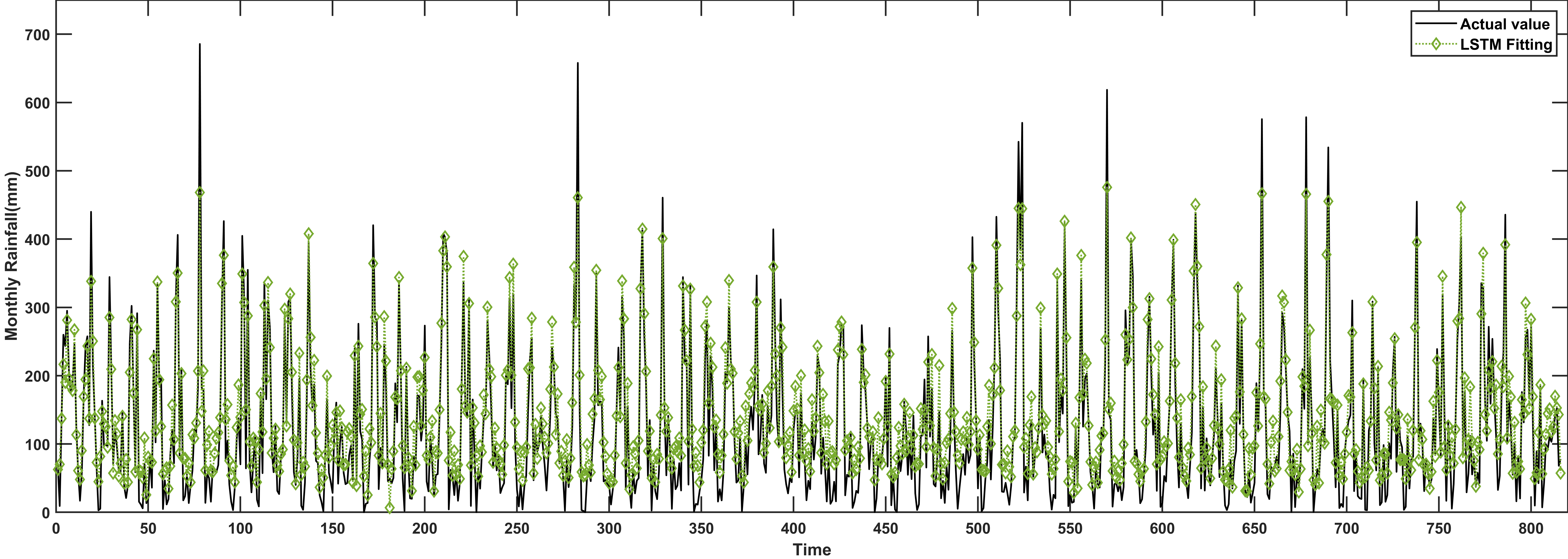}
	\hspace{0.01\textwidth}
	\includegraphics[width=0.30\textwidth,height=0.20\textheight]{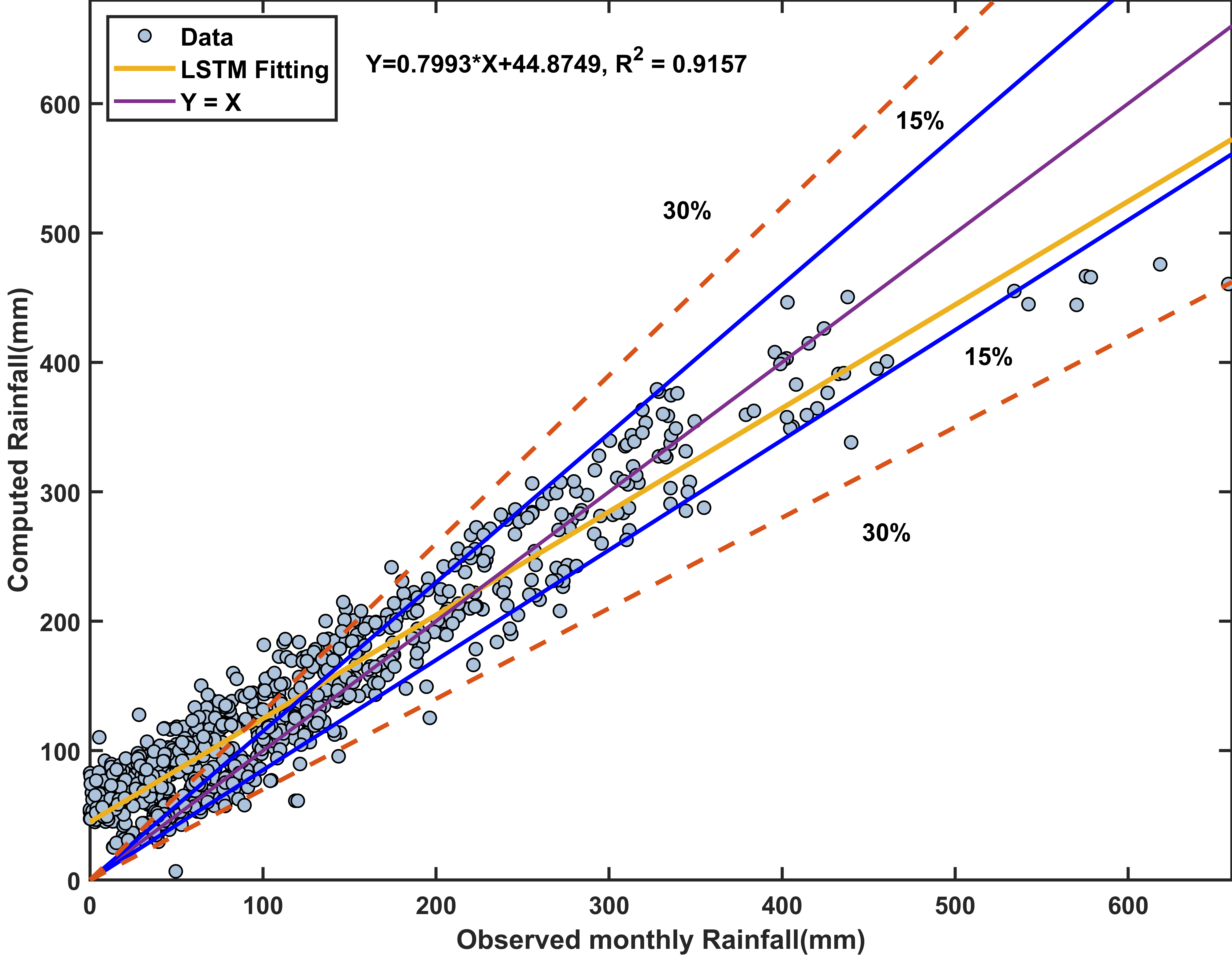}
	\caption{Fitting performance of LSTM on the training subset. Left: time-series comparison; Right: scatter plot with deviation bounds.}
	\label{fig:fitlstm}
\end{figure}

Fig.~\ref{fig:fitlstm} presents the fitting performance of LSTM. The fitted series (yellow stars) follows the observed rainfall reasonably well but systematically underestimates the high monthly peaks. The regression line $Y = 0.7993X + 44.8749$ ($R^2 = 0.9157$) confirms this behaviour: the slope remains well below unity and the intercept is strongly positive, and a number of high-rainfall points fall outside the $\pm 15\%$ band.

\begin{figure}[htbp]
	\centering
	\includegraphics[width=0.64\textwidth,height=0.20\textheight]{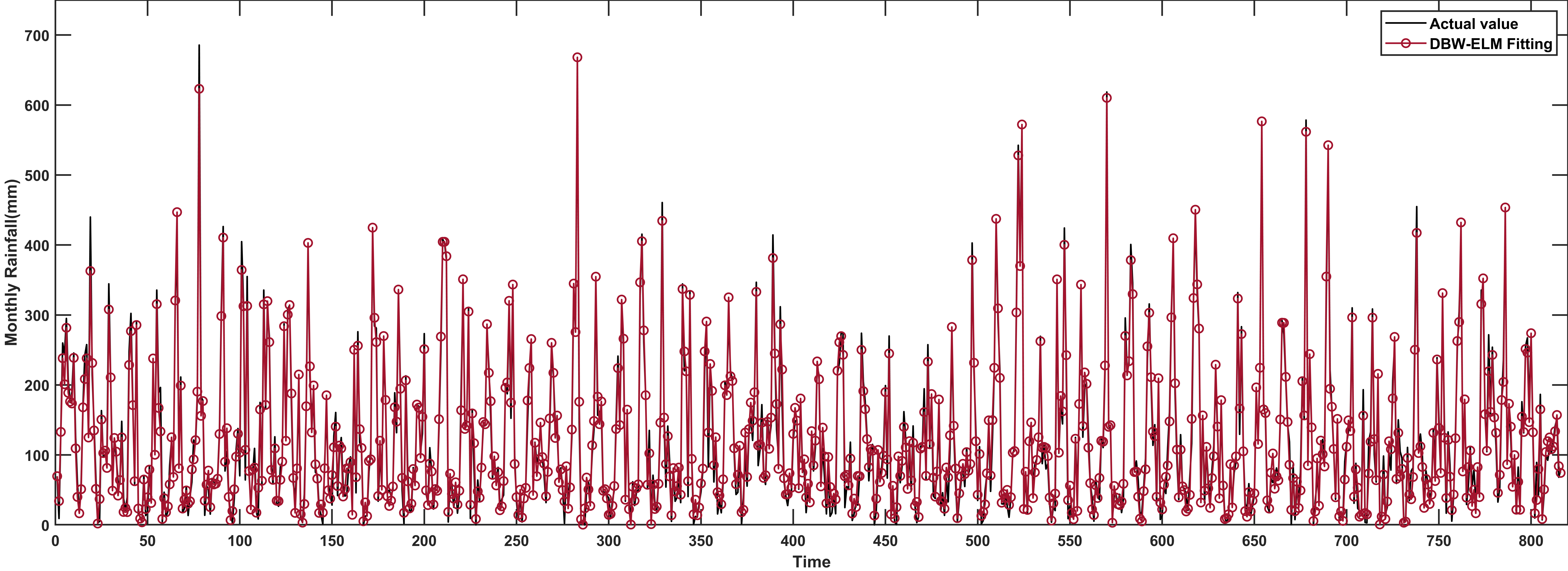}
	\hspace{0.01\textwidth}
	\includegraphics[width=0.30\textwidth,height=0.20\textheight]{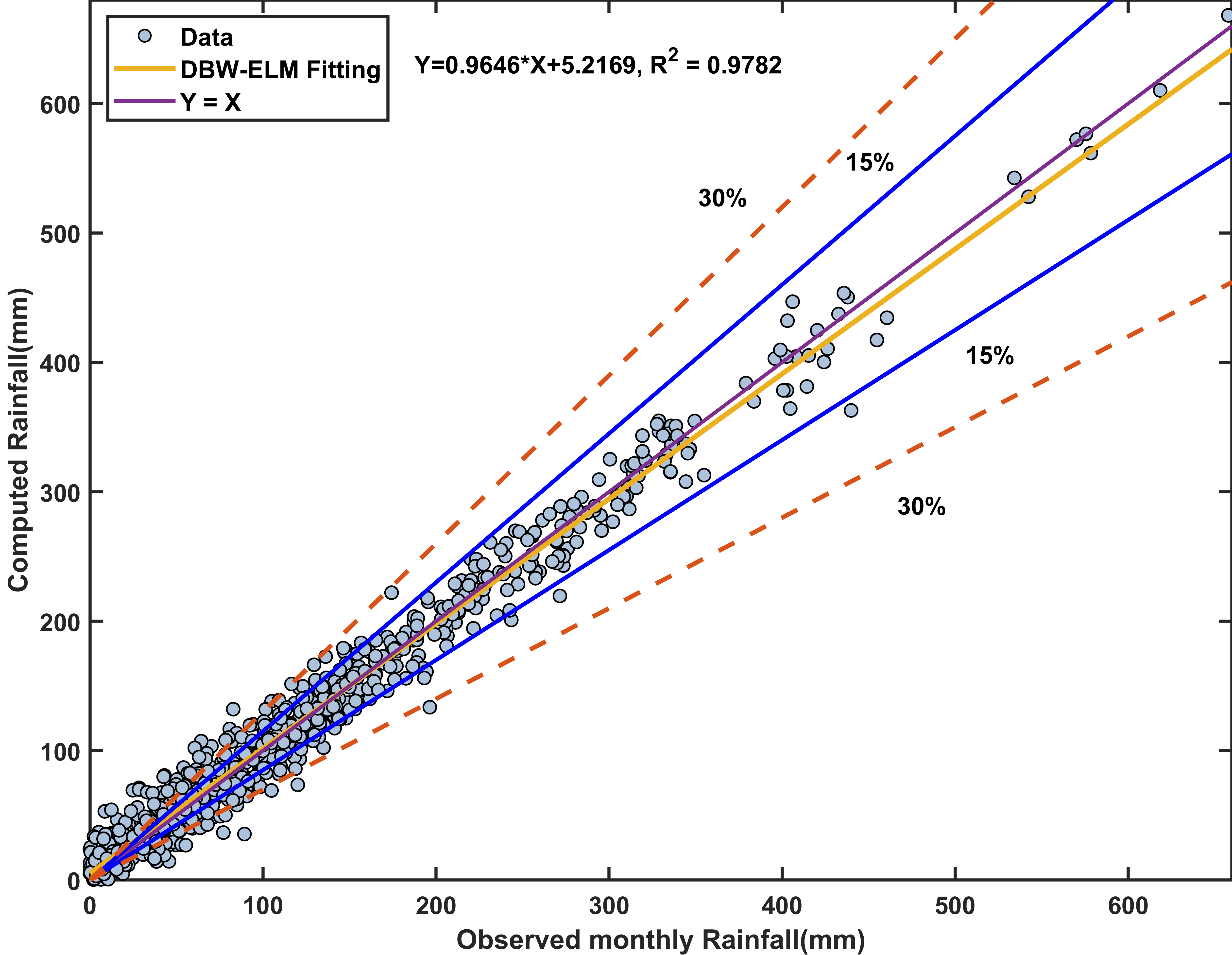}
	\caption{Fitting performance of DBW-ELM on the training subset. Left: time-series comparison; Right: scatter plot with deviation bounds.}
	\label{fig:fitdbw}
\end{figure}

Fig.~\ref{fig:fitdbw} presents the fitting performance of the proposed DBW-ELM. The fitted series (purple circles) almost coincides with the observed rainfall throughout the record, including at peak magnitudes. The regression line $Y = 0.9646X + 5.2169$ ($R^2 = 0.9782$) lies closest to the $Y = X$ reference line, with the slope nearest unity and the smallest intercept among all five models, and nearly all points fall within the $\pm 15\%$ band. These results indicate that DBW-ELM achieves the best fitting accuracy on the training data, particularly for heavy rainfall events.

\begin{table*}[htp]
	\caption{Comparison of monthly rainfall fitting performance by different methods in the training phase.}
	\label{tab:fittable}
	\centering
	\renewcommand{\arraystretch}{1.5}
	\setlength\tabcolsep{8pt}
	\resizebox{\textwidth}{!}{
		\begin{tabular}{lcccccc} \hline
			Model & RMSE (mm) & MAE (mm) & $R^{2}$ & NSE & WI \\ \hline
			ELM-AdaBoost & 42.0319 & 34.7488 & 0.9287 & 0.8546 & 0.9558 \\
			Voting-ELM   & 42.9855 & 36.6743 & 0.9337 & 0.8479 & 0.9534 \\
			XGBoost      & 38.9467 & 34.3192 & 0.8783 & 0.8752 & 0.9655 \\
			LSTM         & 40.2236 & 32.0087 & 0.9157 & 0.8668 & 0.9602 \\
			\textbf{DBW-ELM} & \textbf{16.3644} & \textbf{12.6645} & \textbf{0.9782} & \textbf{0.9779} & \textbf{0.9943} \\ \hline
			\multicolumn{6}{l}{\footnotesize *Bold values indicate the best performance in each column.}
	\end{tabular}}
\end{table*}

Table~\ref{tab:fittable} summarises the fitting accuracy of the five models on the training subset; lower RMSE and MAE values indicate smaller prediction errors, whereas higher $R^2$, NSE, and WI values indicate better agreement with the observed series. Among the four benchmark models, XGBoost attains the lowest RMSE (38.9467 mm) as well as the highest NSE (0.8752) and WI (0.9655), while LSTM achieves the lowest benchmark MAE (32.0087 mm) and Voting-ELM the highest benchmark $R^2$ (0.9337). The benchmark metrics, however, do not rank the models consistently: Voting-ELM attains a higher $R^2$ than XGBoost despite its larger RMSE and MAE. Such discrepancies reflect the known limitations of single-metric assessment and motivate the use of complementary indicators such as NSE and WI.

DBW-ELM outperforms all benchmarks on every metric. Its RMSE (16.3644 mm) and MAE (12.6645 mm) are 58.0\% and 63.1\% lower than the corresponding metrics of XGBoost, the strongest benchmark overall, and its $R^2$ (0.9782), NSE (0.9779), and WI (0.9943) are the highest of all models. In particular, its NSE approaches 1, well above the 0.85--0.88 range of the benchmarks, showing that the proposed model reproduces not only the overall precipitation level but also the local variability of the training series. These quantitative results corroborate the graphical evidence in Figs.~\ref{fig:fitadaboost}--\ref{fig:fitdbw}: the fitted curve of DBW-ELM tracks the observed rainfall most closely, including at peak magnitudes, whereas the benchmark models systematically underestimate heavy rainfall events. The consistently superior performance of DBW-ELM confirms that the diversity-based weighting strategy improves the fitting accuracy of the ELM ensemble.

\subsection{Forecasting performance on the testing subset}
\label{subsec:forecast}

\begin{figure}[htbp]
	\centering
	\includegraphics[width=0.64\textwidth,height=0.20\textheight]{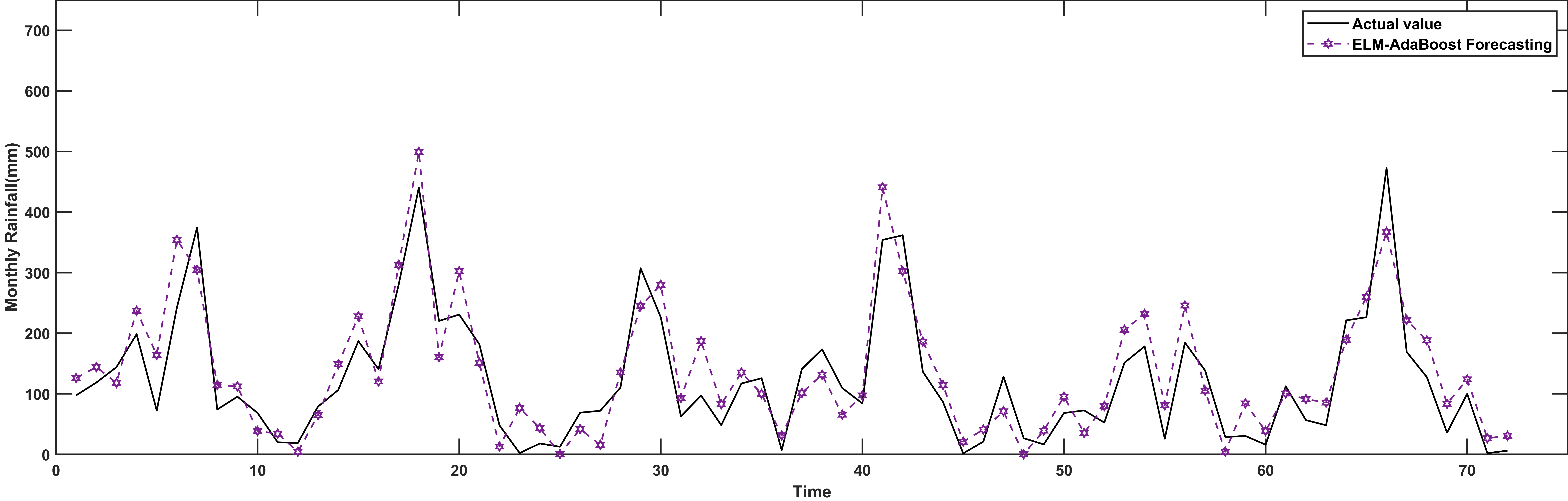}
	\hspace{0.01\textwidth}
	\includegraphics[width=0.30\textwidth,height=0.20\textheight]{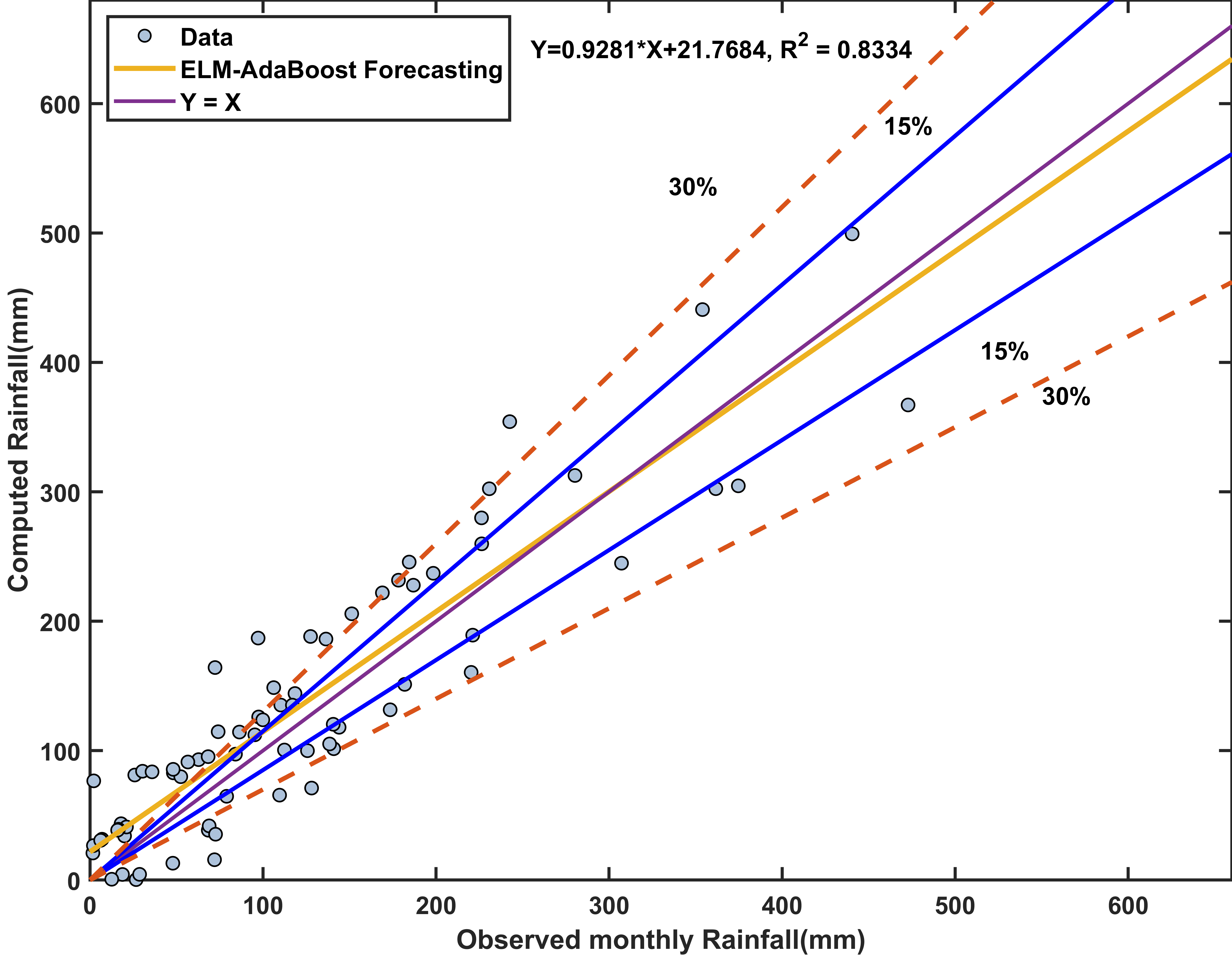}
	\caption{Forecasting performance of ELM-AdaBoost on the testing subset. Left: time-series comparison; Right: scatter plot with deviation bounds.}
	\label{fig:fcadaboost}
\end{figure}

\begin{figure}[htbp]
	\centering
	\includegraphics[width=0.64\textwidth,height=0.20\textheight]{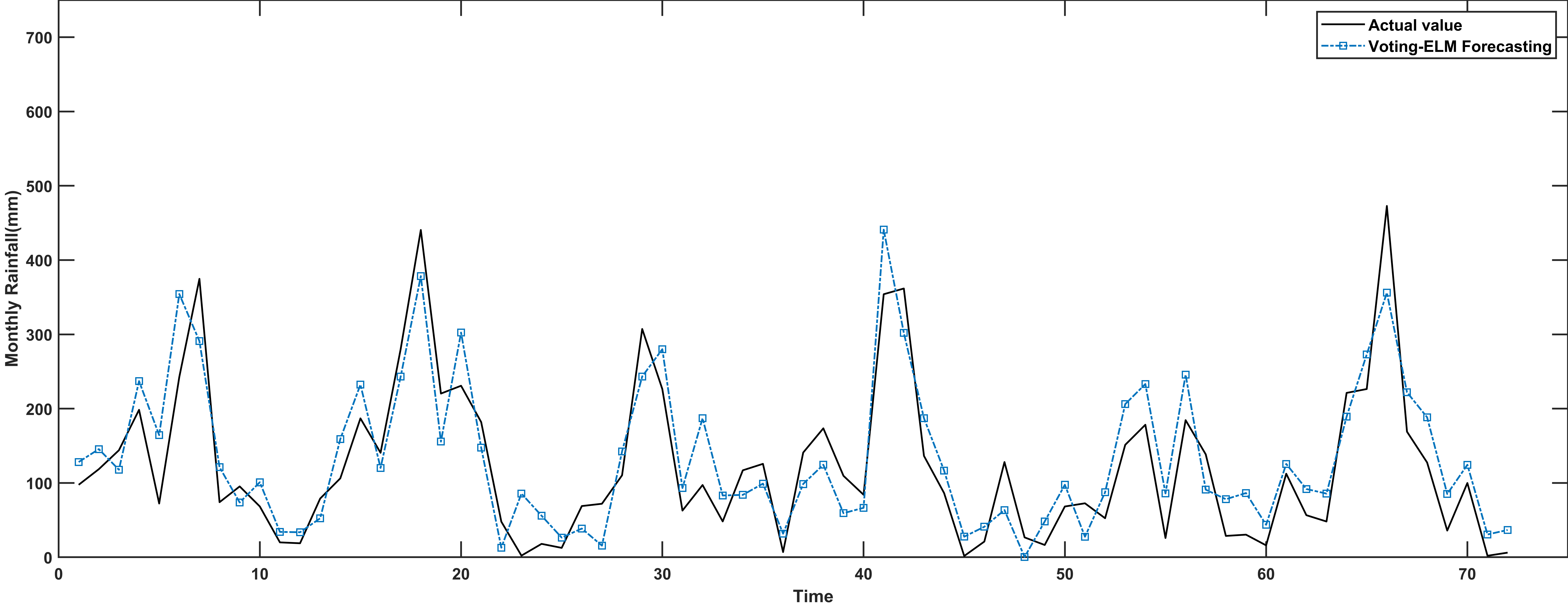}
	\hspace{0.01\textwidth}
	\includegraphics[width=0.30\textwidth,height=0.20\textheight]{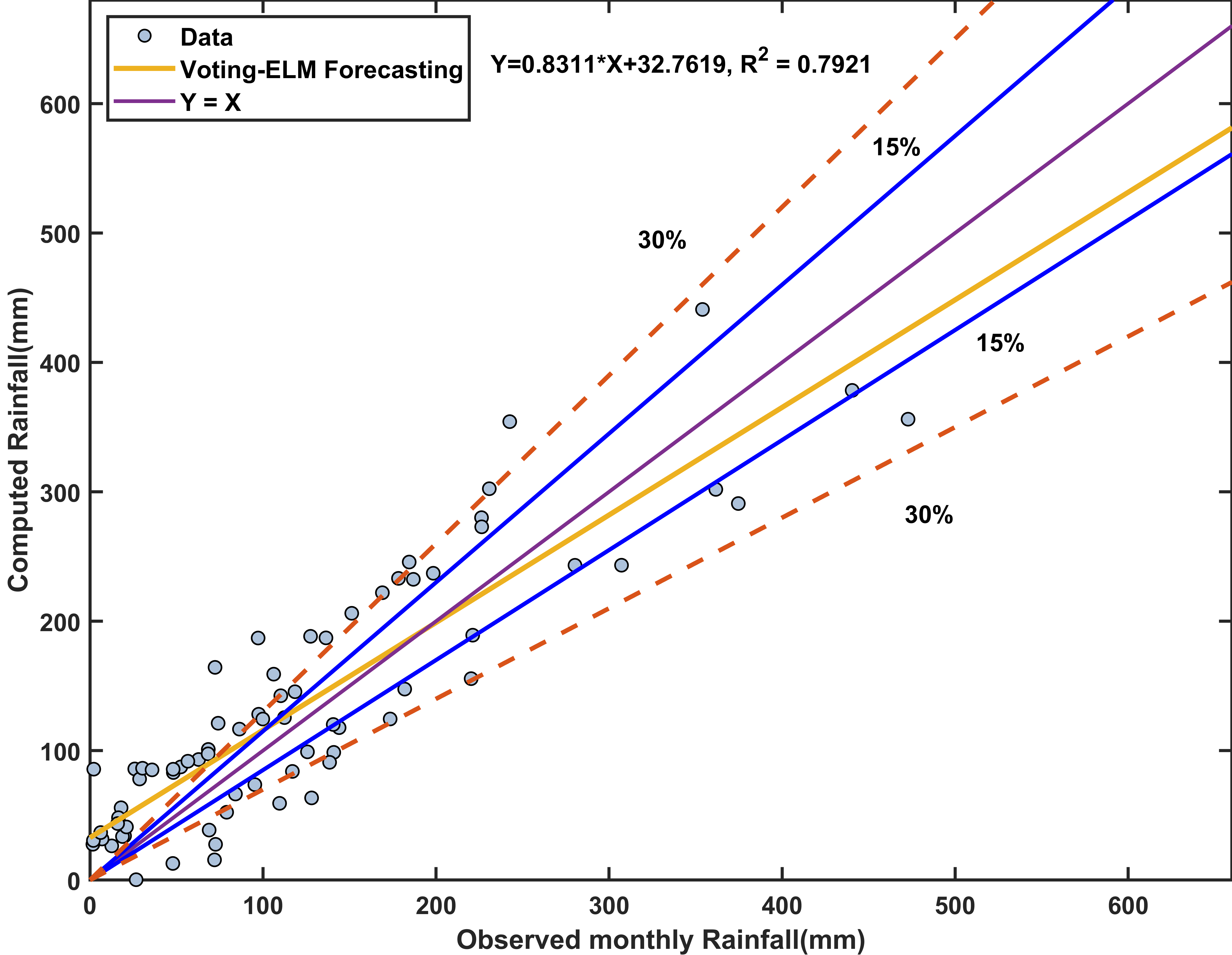}
	\caption{Forecasting performance of Voting-ELM on the testing subset. Left: time-series comparison; Right: scatter plot with deviation bounds.}
	\label{fig:fcvoting}
\end{figure}

\begin{figure}[htbp]
	\centering
	\includegraphics[width=0.64\textwidth,height=0.20\textheight]{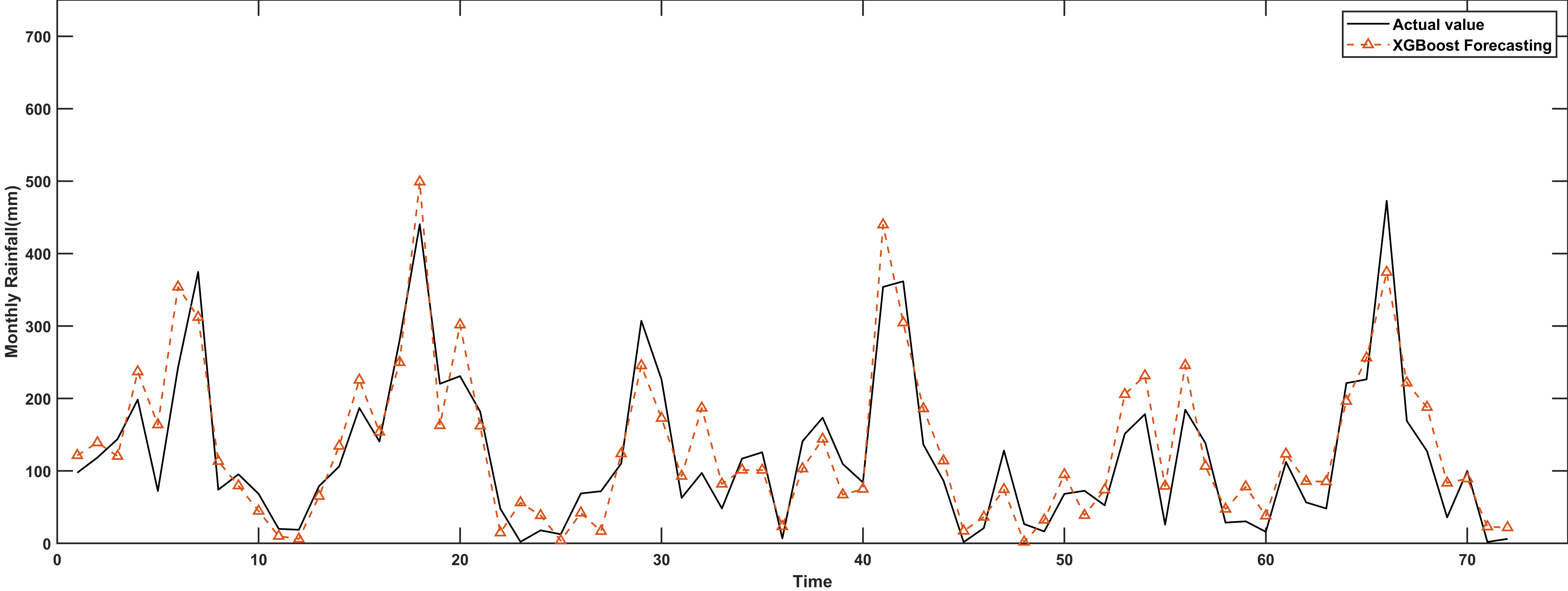}
	\hspace{0.01\textwidth}
	\includegraphics[width=0.30\textwidth,height=0.20\textheight]{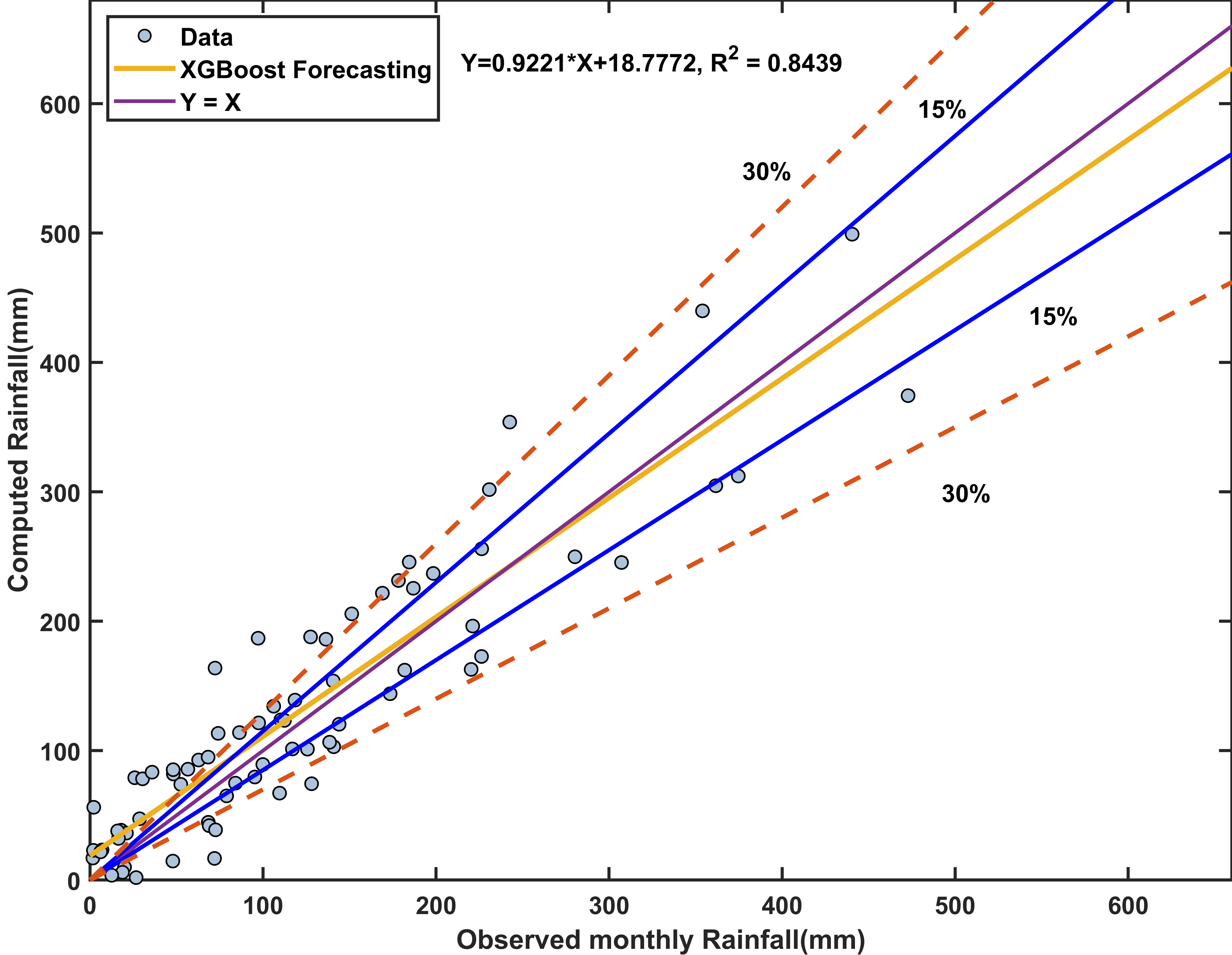}
	\caption{Forecasting performance of XGBoost on the testing subset. Left: time-series comparison; Right: scatter plot with deviation bounds.}
	\label{fig:fcxgb}
\end{figure}

\begin{figure}[htbp]
	\centering
	\includegraphics[width=0.64\textwidth,height=0.20\textheight]{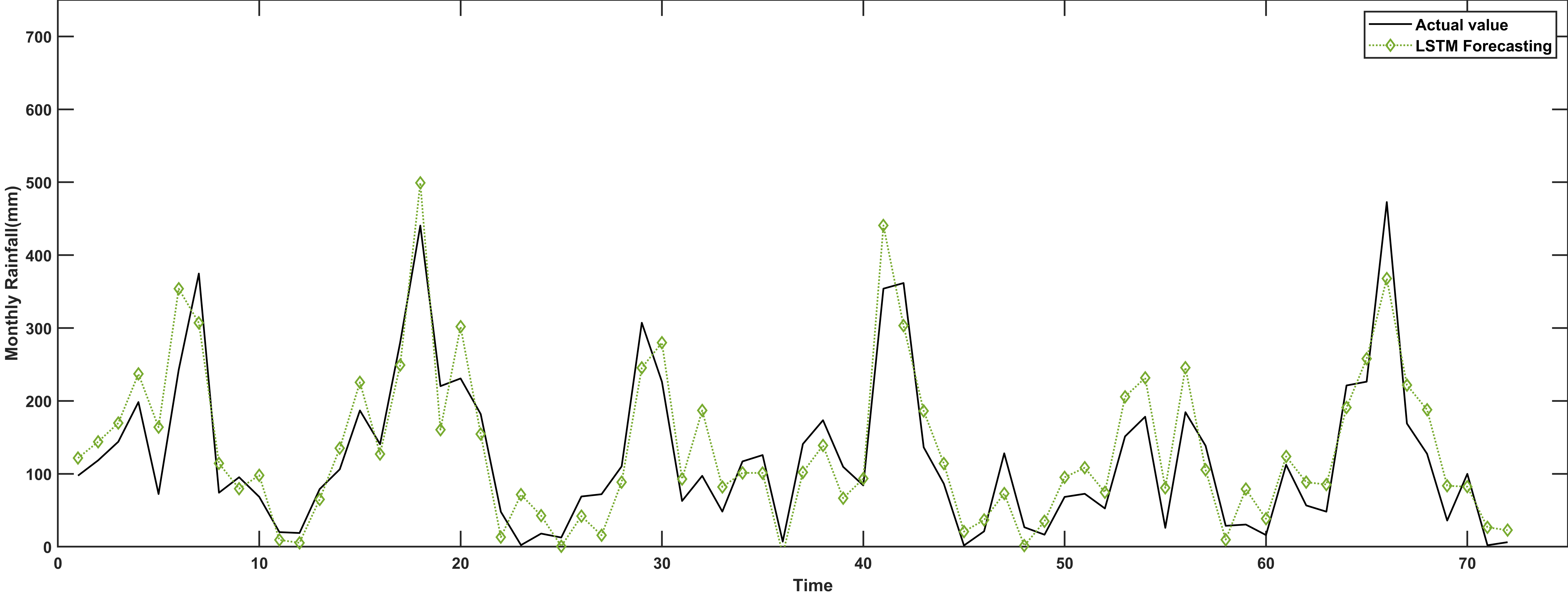}
	\hspace{0.01\textwidth}
	\includegraphics[width=0.30\textwidth,height=0.20\textheight]{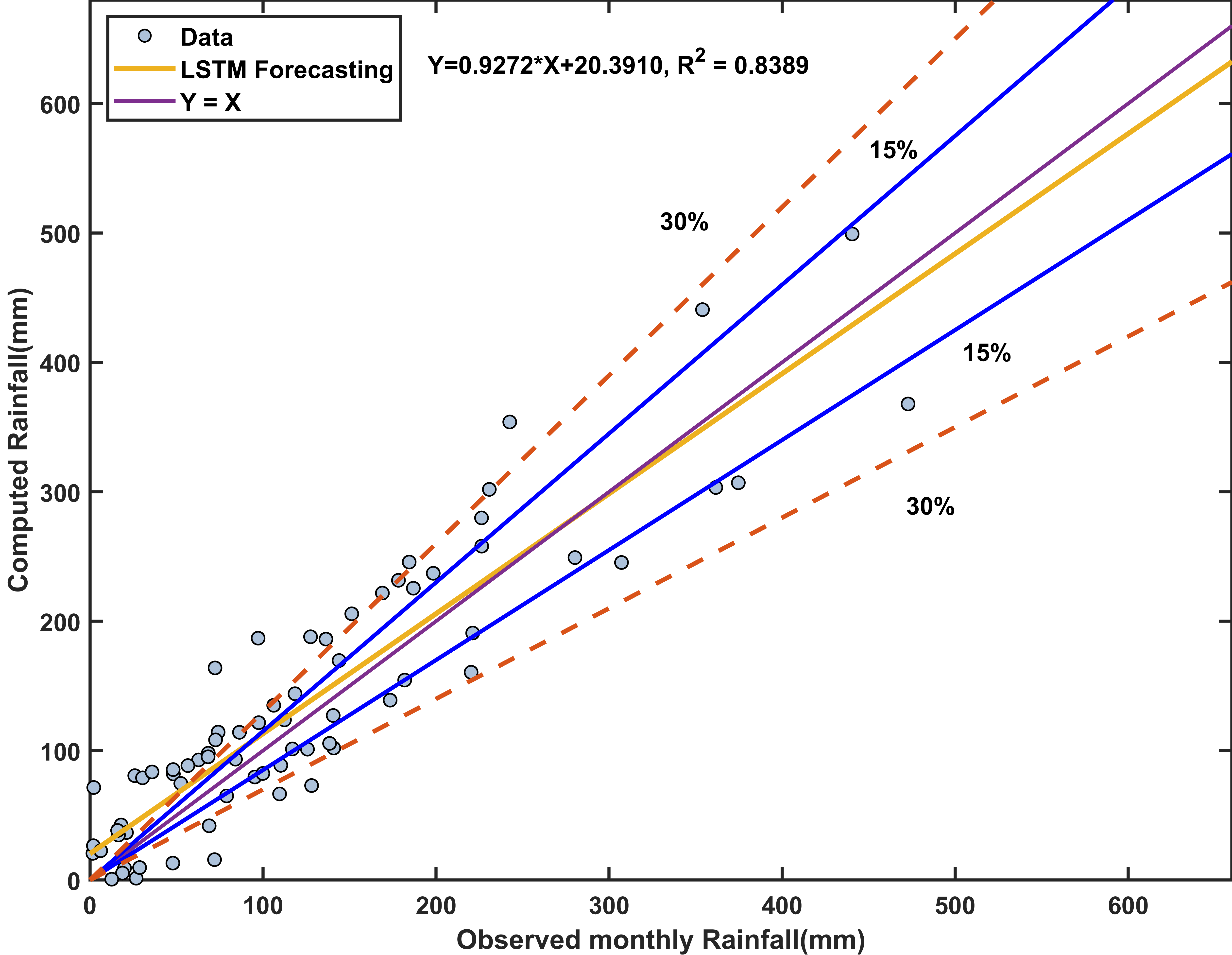}
	\caption{Forecasting performance of LSTM on the testing subset. Left: time-series comparison; Right: scatter plot with deviation bounds.}
	\label{fig:fclstm}
\end{figure}

\begin{figure}[htbp]
	\centering
	\includegraphics[width=0.64\textwidth,height=0.20\textheight]{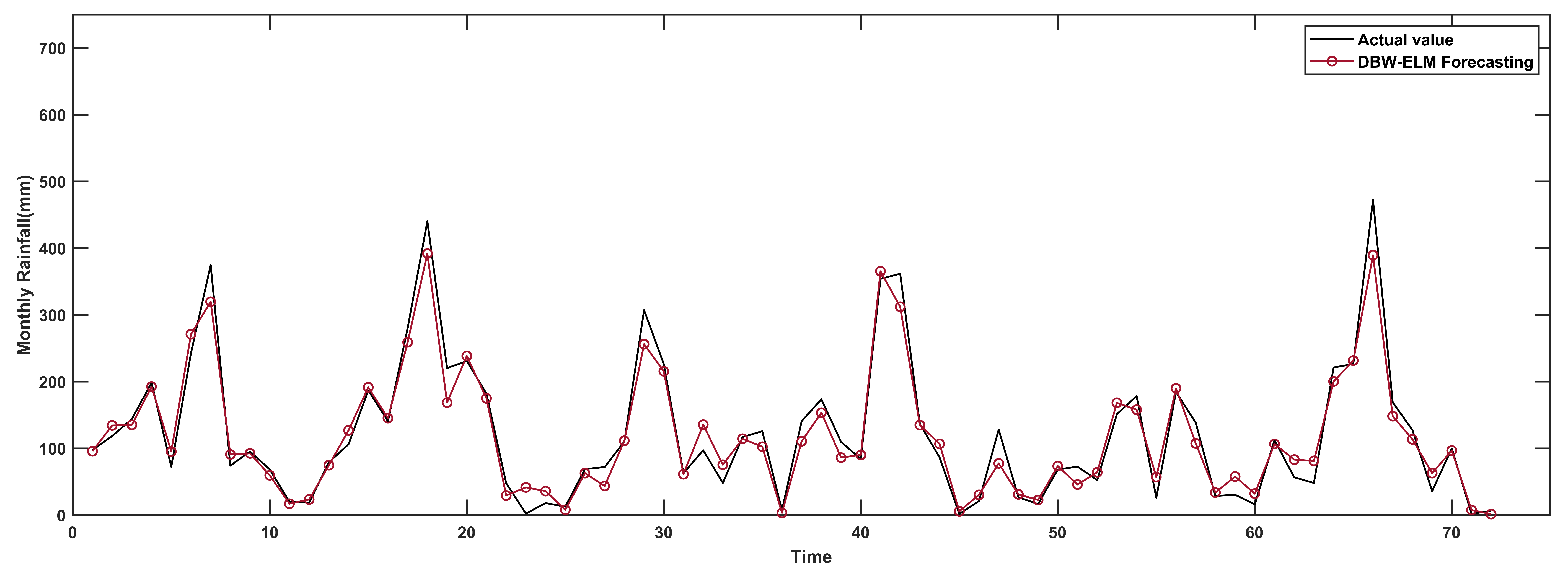}
	\hspace{0.01\textwidth}
	\includegraphics[width=0.30\textwidth,height=0.20\textheight]{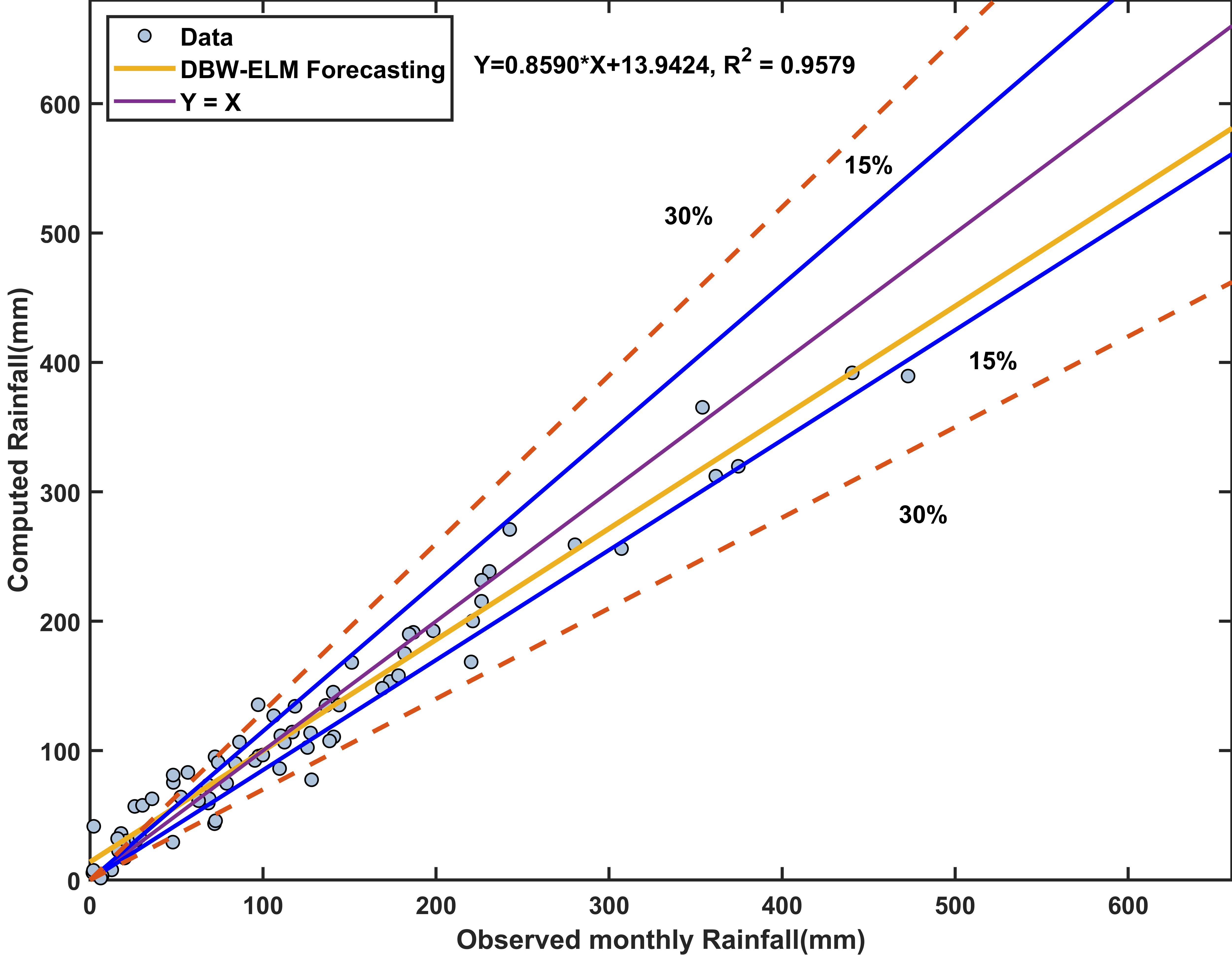}
	\caption{Forecasting performance of DBW-ELM on the testing subset. Left: time-series comparison; Right: scatter plot with deviation bounds.}
	\label{fig:fcdbw}
\end{figure}

To assess generalisation, the trained models were applied to the 72 monthly rainfall samples withheld from training. Figs.~\ref{fig:fcadaboost}--\ref{fig:fcdbw} present the forecasting results in the same format as the fitting analysis: the left panel compares the forecast series with the observed rainfall, and the right panel gives the scatter plot of forecast versus observed values with the fitted regression line and the $\pm 15\%$ and $\pm 30\%$ deviation bounds.

Fig.~\ref{fig:fcadaboost} presents the forecasts of ELM-AdaBoost. The forecast series (purple stars) reproduces the overall wet--dry alternation of the testing period, but the peak errors are visibly larger than in the fitting phase. Several moderate peaks are overestimated by roughly 60--90 mm, whereas the major peaks are underestimated, the largest deviation occurring at the highest observed peak near the end of the record ($\sim$470 mm), where the forecast falls short by more than 100 mm. The regression line $Y = 0.9281X + 21.7684$ ($R^2 = 0.8334$) lies close to the $Y = X$ reference, yet a number of points fall outside the $\pm 15\%$ band, indicating reduced accuracy for unseen data.

Fig.~\ref{fig:fcvoting} presents the forecasts of Voting-ELM, which exhibit the largest deviations among the benchmark models. The forecast series (blue squares) fluctuates strongly: it overshoots several moderate peaks by 70--90 mm, produces spurious peaks at some near-zero-rainfall months, and falls short of the major peaks by 60--120 mm, with the largest deviation at the highest observed peak. The regression line $Y = 0.8311X + 32.7619$ yields the lowest $R^2$ (0.7921) of all models, and a considerable fraction of the points lie outside the $\pm 15\%$ band, indicating that simple voting generalises poorly on unseen data.

Fig.~\ref{fig:fcxgb} presents the forecasts of XGBoost, the strongest benchmark in this phase. The forecast series (orange triangles) follows the observed rainfall closely for most of the record, but it still overshoots several moderate peaks by about 60--90 mm and underestimates the major peaks, with a deviation close to 100 mm at the highest one. Its regression line $Y = 0.9221X + 18.7772$ attains the highest benchmark $R^2$ (0.8439), with most points within the $\pm 15\%$ band.

Fig.~\ref{fig:fclstm} presents the forecasts of LSTM. The forecast series (green diamonds) behaves similarly to ELM-AdaBoost, tracking the general pattern while overestimating several moderate peaks by 60--90 mm and underestimating the major peaks, again by close to 100 mm at the highest one. The regression line $Y = 0.9272X + 20.3910$ gives $R^2 = 0.8389$. As in the fitting phase, several high-rainfall points fall outside the $\pm 15\%$ band, reflecting the limited ability of LSTM to extrapolate extreme events.

Fig.~\ref{fig:fcdbw} presents the forecasts of the proposed DBW-ELM. The forecast series (red circles) almost coincides with the observed rainfall across the entire testing period, including the rising and recession limbs of each storm event. At the major peaks, where the benchmarks deviate by 60--120 mm, the deviation of DBW-ELM remains below about 55 mm everywhere except the highest peak ($\sim$470 mm), which is underestimated by about 80 mm. The mean forecast error over the testing period is close to zero, in contrast to the positive bias of roughly 9--13 mm for the four benchmarks. The regression line $Y = 0.8590X + 13.9424$ achieves $R^2 = 0.9579$, the highest of all models, and nearly all points fall within the $\pm 15\%$ band, showing that the diversity-based weighting strategy preserves its advantage on unseen data.

\begin{table*}[htp]
	\caption{Comparison of monthly rainfall forecasting performance by different methods in the testing phase.}
	\label{tab:fctable}
	\centering
	\renewcommand{\arraystretch}{1.5}
	\setlength\tabcolsep{10pt}
	\resizebox{\textwidth}{!}{
		\begin{tabular}{lcccccc} \hline
			Model & RMSE (mm) & MAE (mm) & $R^{2}$ & NSE & WI \\ \hline
			ELM-AdaBoost & 46.1985 & 40.5632 & 0.8334 & 0.8076 & 0.9511 \\
			Voting-ELM   & 49.6932 & 44.5214 & 0.7921 & 0.7774 & 0.9378 \\
			XGBoost      & 43.5387 & 37.0562 & 0.8439 & 0.8291 & 0.9560 \\
			LSTM         & 44.9489 & 38.7348 & 0.8389 & 0.8179 & 0.9535 \\
			\textbf{DBW-ELM} & \textbf{24.3333} & \textbf{18.0971} & \textbf{0.9579} & \textbf{0.9466} & \textbf{0.9847} \\ \hline
			\multicolumn{6}{l}{\footnotesize *Bold values indicate the best performance in each column.}
	\end{tabular}}
\end{table*}

Table~\ref{tab:fctable} quantifies the forecasting accuracy of the five models on the testing subset. The ranking of the benchmarks is consistent across all five metrics: XGBoost performs best (RMSE 43.5387 mm, MAE 37.0562 mm, $R^2$ 0.8439, NSE 0.8291, WI 0.9560), followed by LSTM, ELM-AdaBoost, and Voting-ELM. DBW-ELM again outperforms every benchmark on all metrics, with an RMSE of 24.3333 mm and MAE of 18.0971 mm, corresponding to reductions of 44.1\% and 51.2\% relative to the best benchmark. Its $R^2$ (0.9579), NSE (0.9466), and WI (0.9847) are also the highest, with an NSE close to 1 and well above the 0.78--0.83 range of the benchmarks. Although the accuracy of all models degrades from the training to the testing phase, the performance loss of DBW-ELM is the smallest among the five models: its NSE and WI decrease by only 0.031 and 0.010, respectively, compared with decreases of 0.046--0.071 and 0.005--0.016 for the benchmarks. These results demonstrate that DBW-ELM not only fits the training data accurately but also generalises reliably to unseen monthly rainfall series, whereas the benchmark models, despite their comparatively high regression slopes, exhibit larger scatter and systematic peak errors on the testing data.

\begin{table*}[htp]
	\caption{Fitting (training) and forecasting (testing) RMSE and NSE of the five models at the Liuzhou, Guilin, and Nanning stations.}
	\label{tab:stations}
	\centering
	\renewcommand{\arraystretch}{1.4}
	\setlength\tabcolsep{5pt}
	\footnotesize
	\resizebox{\textwidth}{!}{
		\begin{tabular}{lcccccccccccc} \hline
			& \multicolumn{4}{c}{Liuzhou} & \multicolumn{4}{c}{Guilin} & \multicolumn{4}{c}{Nanning} \\
			\cline{2-5} \cline{6-9} \cline{10-13}
			& \multicolumn{2}{c}{Fitting} & \multicolumn{2}{c}{Forecasting} & \multicolumn{2}{c}{Fitting} & \multicolumn{2}{c}{Forecasting} & \multicolumn{2}{c}{Fitting} & \multicolumn{2}{c}{Forecasting} \\
			\cline{2-3} \cline{4-5} \cline{6-7} \cline{8-9} \cline{10-11} \cline{12-13}
			Model & RMSE & NSE & RMSE & NSE & RMSE & NSE & RMSE & NSE & RMSE & NSE & RMSE & NSE \\ \hline
			ELM-AdaBoost & 42.0319 & 0.8546 & 46.1985 & 0.8076 & 43.0570 & 0.9084 & 43.9527 & 0.9456 & 43.1571 & 0.8132 & 43.1131 & 0.7524 \\
			Voting-ELM   & 42.9855 & 0.8479 & 49.6932 & 0.7774 & 41.8784 & 0.9134 & 48.4315 & 0.9340 & 41.2694 & 0.8292 & 42.7934 & 0.7560 \\
			XGBoost      & 38.9467 & 0.8752 & 43.5387 & 0.8291 & 41.5141 & 0.9149 & 45.9574 & 0.9405 & 40.9162 & 0.8321 & 42.1748 & 0.7630 \\
			LSTM         & 40.2236 & 0.8668 & 44.9489 & 0.8179 & 39.6508 & 0.9223 & 39.4434 & 0.9562 & 38.9751 & 0.8477 & 39.7589 & 0.7894 \\
			\textbf{DBW-ELM} & \textbf{16.3644} & \textbf{0.9779} & \textbf{24.3333} & \textbf{0.9466} & \textbf{18.1285} & \textbf{0.9838} & \textbf{21.3557} & \textbf{0.9872} & \textbf{16.4637} & \textbf{0.9728} & \textbf{20.4093} & \textbf{0.9445} \\ \hline
			\multicolumn{13}{l}{\footnotesize *Bold values indicate the best performance in each column.}
	\end{tabular}}
\end{table*}

To examine the transferability of the proposed framework, the same experimental procedure was applied to the monthly rainfall series of Guilin and Nanning, two neighbouring stations in Guangxi. An identical chronological split (816 training and 72 testing samples), preprocessing pipeline, and hyperparameter-search protocol were adopted across all three sites. Table~\ref{tab:stations} summarises the fitting and forecasting RMSE and NSE of the five models at the three stations; the complete five-metric results for the two additional stations are provided in the supplementary material. Two observations emerge. First, DBW-ELM attains the best fitting and forecasting RMSE and NSE at both additional stations, reducing the testing RMSE by 45.9\% and 48.7\% relative to the strongest benchmark at Guilin and Nanning, respectively, consistent with the 44.1\% reduction observed at Liuzhou. The percentage reduction is defined as $(RMSE_{\text{benchmark}} - RMSE_{\text{DBW-ELM}})/RMSE_{\text{benchmark}} \times 100\%$. Second, the identity of the strongest benchmark varies across stations (XGBoost at Liuzhou, LSTM at Guilin and Nanning), whereas DBW-ELM consistently ranks first. This indicates that the advantage of the dynamic bootstrap-weighted ensemble is not tied to a particular station or to the inherent weakness of a specific benchmark model.

\begin{table*}[htp]
	\caption{Paired bootstrap ($B = 1000$) 95\% confidence intervals of the RMSE difference (DBW-ELM minus benchmark, mm) at the three stations. Negative intervals that exclude zero indicate a statistically significant advantage of DBW-ELM at the 5\% level.}
	\label{tab:boot}
	\centering
	\renewcommand{\arraystretch}{1.4}
	\setlength\tabcolsep{7pt}
	\resizebox{\textwidth}{!}{
		\begin{tabular}{llcccc} \hline
			Station & Phase & ELM-AdaBoost & Voting-ELM & XGBoost & LSTM \\ \hline
			Liuzhou & Training & $-27.5$ to $-23.8$ & $-28.3$ to $-25.0$ & $-24.8$ to $-20.5$ & $-25.9$ to $-21.8$ \\
			Liuzhou & Testing  & $-27.3$ to $-16.9$ & $-30.1$ to $-20.8$ & $-25.0$ to $-13.9$ & $-26.2$ to $-15.6$ \\
			Guilin  & Training & $-30.0$ to $-19.8$ & $-29.0$ to $-18.4$ & $-28.6$ to $-18.3$ & $-26.5$ to $-16.4$ \\
			Guilin  & Testing  & $-41.7$ to $-9.0$  & $-44.6$ to $-15.0$ & $-43.2$ to $-11.3$ & $-33.9$ to $-6.9$ \\
			Nanning & Training & $-28.1$ to $-25.1$ & $-26.0$ to $-23.5$ & $-25.8$ to $-23.0$ & $-23.8$ to $-21.1$ \\
			Nanning & Testing  & $-37.7$ to $-6.8$  & $-31.6$ to $-13.9$ & $-32.9$ to $-11.4$ & $-28.7$ to $-10.9$ \\ \hline
	\end{tabular}}
\end{table*}

To assess the statistical significance of the observed improvements, a paired bootstrap analysis with $B = 1000$ resamples was conducted for each station and phase. In each replicate, the sample indices were resampled with replacement, the RMSE of every model was recomputed on the resampled data, and the difference between DBW-ELM and each benchmark was recorded. Table~\ref{tab:boot} reports the 95\% confidence intervals of the RMSE difference (DBW-ELM minus benchmark). All 24 intervals lie entirely below zero, confirming that the accuracy advantage of DBW-ELM over every benchmark is statistically significant at the 5\% level at all three stations, in both the fitting and forecasting phases. While the fitting-phase results reflect in-sample performance, the forecasting-phase intervals provide direct evidence for out-of-sample generalisation.

In summary, DBW-ELM achieves the best performance in both the fitting and forecasting phases. It attains the lowest RMSE and MAE and the highest $R^2$, NSE, and WI on both the training and testing subsets, and the same ranking holds at the Guilin and Nanning stations, with margins over the strongest benchmark that remain large under data unseen during training. More importantly, the advantage of DBW-ELM is most pronounced for heavy-rainfall peaks, which are precisely the events of greatest concern in operational hydrology: the benchmark models either systematically underestimate such peaks or overshoot them, whereas DBW-ELM reproduces both the overall wet--dry pattern and the extreme values with small errors. Reliable forecasting of extreme monthly rainfall is essential for flood early warning, reservoir operation, and water resources allocation. Given its high accuracy, stable generalisation, and low computational cost inherited from the ELM framework, DBW-ELM is a promising tool for practical monthly rainfall forecasting and related decision-making applications.

\section{Conclusions}
\label{sec:con}

Accurate monthly rainfall forecasting is essential for flood early warning, reservoir operation, and water resources allocation, yet the strong nonlinearity and nonstationarity of rainfall series continue to challenge both statistical and machine-learning models. This study proposed the Dynamic Bootstrap-Weighted Ensemble Extreme Learning Machine (DBW-ELM), an ensemble strategy that addresses the error-amplification limitation of AdaBoost regression---wherein retraining on the full training set allows extreme samples to dominate later iterations---by training each boosting round on a stochastically recomposed bootstrap subset drawn from the current sample-weight distribution. The strategy is further complemented by a heterogeneous pool of five ELM variants selected by deterministic round-robin cycling, which guarantees balanced representation of all feature mappings at constant selection cost. The main conclusions are as follows.

(1) On the 888-month rainfall series, DBW-ELM attained the best fitting accuracy among the five models. It achieved the lowest RMSE (16.3644 mm) and MAE (12.6645 mm) and the highest $R^2$ (0.9782), NSE (0.9779), and WI (0.9943) on the 816 training samples, reducing RMSE by 58.0\% relative to the strongest benchmark; its regression line lay closest to the perfect-agreement reference, with nearly all samples within the $\pm 15\%$ deviation band.

(2) The advantage of DBW-ELM persisted under temporal generalisation. On the 72 chronologically held-out testing samples it again outperformed all benchmarks on every metric (RMSE 24.3333 mm, MAE 18.0971 mm, $R^2$ 0.9579, NSE 0.9466, WI 0.9847), with reductions of 44.1\% and 51.2\% in RMSE and MAE relative to the best benchmark, and it showed the smallest performance degradation from the training to the testing phase (NSE decreasing by only 0.031), confirming that the dynamic bootstrap-weighting strategy generalises reliably to unseen data. The same ranking was obtained on the Guilin and Nanning stations, with testing RMSE reductions of 45.9\% and 48.7\% relative to the strongest benchmark, indicating that the advantage of DBW-ELM is not site-specific (all bootstrap 95\% confidence intervals of the RMSE difference exclude zero).

(3) The gain of DBW-ELM is most pronounced for heavy-rainfall peaks, which are the events of greatest operational concern. The benchmark models either systematically underestimated the extreme peaks or overshot moderate ones by 60--110 mm, whereas DBW-ELM reproduced both the overall wet--dry pattern and the extreme values with only slight underestimation at the two highest peaks, indicating that persistently difficult samples were progressively absorbed rather than amplified.

Several limitations of this study should be noted. First, although the five ELM variants span markedly different hypothesis classes, the weak learner pool remains confined to the ELM family; extending the pool with complementary fast regressors, such as regression trees, would test the generality of the round-robin mechanism. Second, the experiments covered three meteorological stations in Guangxi, a humid subtropical region of southern China; the transferability of DBW-ELM to other climatic regions, finer temporal resolutions, and multi-step-ahead forecasting tasks requires further validation. Third, the proposed framework produces deterministic forecasts; extending it to probabilistic or interval forecasting would provide uncertainty information valuable for risk-based decision-making. These directions, together with the low computational cost inherited from the ELM framework, suggest that DBW-ELM is a promising and practically deployable tool for operational monthly rainfall forecasting.

\section*{Declaration of Competing Interest}
The authors declare that they have no known competing financial interests or personal relationships that could have appeared to influence the work reported in this paper.
\section*{Acknowledgment}
This work was supported by the Natural Science Foundation of Guangxi Province (Grant No.~2024GXNSFAA010313), and by the Key Disciplines for Operational Research and Cybernetics of the Education Department of Guangxi Province.

%% Use \subsection commands to start a subsection.

%\section*{References}
\bibliography{referenceswjs2}
\end{document}